\documentclass[10pt,twocolumn,letterpaper]{article}

\usepackage{times}
\usepackage{amsmath}
\usepackage{amssymb}
\usepackage{graphicx}
\usepackage{booktabs}
\usepackage{xspace}
\usepackage[dvipsnames]{xcolor}
\usepackage[numbers,sort&compress]{natbib}
\usepackage{etoolbox}
\usepackage[format=plain,labelformat=simple,labelsep=period,font=small,compatibility=false]{caption}
\usepackage[font=footnotesize,skip=3pt,subrefformat=parens]{subcaption}
\usepackage{float}
\usepackage[hyphens]{url}
\usepackage[shortlabels,inline]{enumitem}
\setlist[itemize]{noitemsep,leftmargin=*,topsep=0em}
\setlist[enumerate]{noitemsep,leftmargin=*,topsep=0em}

\usepackage[letterpaper,left=0.8125in,right=0.8125in,top=0.9in,bottom=1.05in,columnsep=0.3125in]{geometry}
\makeatletter
\def\@seccntformat#1{\csname the#1\endcsname.\enspace}
\def\section{\@startsection{section}{1}{\z@}
  {-10pt plus -2pt minus -2pt}{7pt}{\large\bfseries}}
\def\subsection{\@startsection{subsection}{2}{\z@}
  {-8pt plus -2pt minus -2pt}{5pt}{\fontsize{11}{12.5}\selectfont\bfseries}}
\def\subsubsection{\@startsection{subsubsection}{3}{\z@}
  {-6pt plus -2pt minus -2pt}{3pt}{\normalsize\bfseries}}
\makeatother

\makeatletter
\DeclareRobustCommand\onedot{\futurelet\@let@token\@onedot}
\def\@onedot{\ifx\@let@token.\else.\null\fi\xspace}

\def\etal{\emph{et al}\onedot}
\makeatother

\usepackage{microtype}
\usepackage{tabularx}
\usepackage{framed}
\definecolor{shadecolor}{rgb}{0.93,0.93,0.93}
\newcounter{insight}
\newenvironment{insight}{\par\vspace{1.5pt}\noindent\begin{minipage}{\linewidth}\setlength{\FrameSep}{3.5pt}\begin{snugshade}\noindent}{\end{snugshade}\end{minipage}\par\vspace{1.5pt}}
\newcommand{\insighttitle}{\refstepcounter{insight}\textbf{Insight \theinsight.}~}

\makeatletter
\def\@maketitle{%
  \newpage
  \null
  \vskip .25in
  \begin{center}
    {\Large\bfseries \@title \par}
    \vspace*{18pt}
    {\large
      \lineskip .5em
      \begin{tabular}[t]{c}
        \@author
      \end{tabular}
      \par
    }
    \vskip .5em
  \end{center}
  \vspace*{4pt}
  \centering
\includegraphics[width=0.94\linewidth]{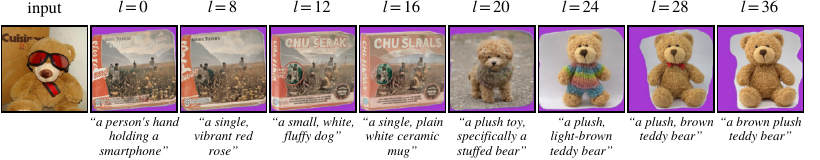}
\captionsetup{hypcap=false}
\captionof{figure}{\textbf{Paintscope paints what a VLM has read after its first $l$ layers.}
The text may read the input image only within the first $l$ layers, and the final text state is handed to the image generator that shares the VLM's weights. Each panel is the painter's picture for one fixed seed, and the quote under it is taken verbatim from what the model itself writes from the same state.}
\captionsetup{hypcap=true}
\label{fig:teaser}
\vspace{4pt}

  \par
  \vspace*{8pt}
}
\makeatother

\renewenvironment{abstract}{%
  \centerline{\large\bfseries Abstract}%
  \vspace*{4pt}\noindent\itshape\ignorespaces%
}{%
  \vspace*{10pt}%
}

\definecolor{linkblue}{rgb}{0.21,0.49,0.74}
\usepackage[breaklinks,colorlinks,allcolors=linkblue]{hyperref}
\usepackage[capitalize]{cleveref}
\crefname{section}{Sec.}{Secs.}
\Crefname{section}{Section}{Sections}
\Crefname{table}{Table}{Tables}
\crefname{table}{Tab.}{Tabs.}

\newcommand{\attImages}{148}
\newcommand{\attObjs}{334}
\newcommand{\attRemEighteen}{0.50}

\newcommand{\attRemNine}{0.98}
\newcommand{\attRemTwentySeven}{0.01}

\newcommand{\attnBand}{10--24}
\newcommand{\blurN}{10}
\newcommand{\blurPopeThirtyTwo}{0.50}
\newcommand{\cMidDeltaFtwo}{0.08}
\newcommand{\cMidDeltaFtwoCI}{[0.03, 0.13]}
\newcommand{\cMidDeltaMax}{0.06}
\newcommand{\cMidDeltaMaxCI}{[0.03, 0.09]}
\newcommand{\cMidDeltaThree}{0.08}
\newcommand{\cMidDeltaThreeCI}{[0.05, 0.10]}
\newcommand{\cMidDeltaTwo}{0.09}
\newcommand{\cMidNotSaidGivenDrawnCI}{[33\%, 46\%]}
\newcommand{\cMidNotSaidGivenDrawnPct}{40\%}

\newcommand{\cOneKDgSFtwo}{0.42}
\newcommand{\cOneKDgSFullExpFtwo}{0.37}
\newcommand{\cOneKDgSFullFtwo}{0.36}

\newcommand{\cOneKEosCount}{999}
\newcommand{\cOneKImages}{1{,}000}
\newcommand{\cOneKLargeDgS}{0.50}
\newcommand{\cOneKMedDgS}{0.34}
\newcommand{\cOneKMedTok}{363}
\newcommand{\cOneKPairs}{2{,}187}
\newcommand{\cOneKSayCapFtwo}{0.53}

\newcommand{\cOneKSayFullExpFtwo}{0.75}
\newcommand{\cOneKSayFullFtwo}{0.72}

\newcommand{\cOneKSayRatioCap}{0.51}
\newcommand{\cOneKSayRatioFull}{0.52}
\newcommand{\cOneKSgDFtwo}{0.72}
\newcommand{\cOneKSgDFullExpFtwo}{0.90}

\newcommand{\cOneKSgDFullFtwo}{0.86}
\newcommand{\cOneKSgDFullPct}{86\%}

\newcommand{\cOneKSizeDiff}{0.15}
\newcommand{\cOneKSizeDiffCI}{[0.08, 0.24]}
\newcommand{\cOneKSmallDgS}{0.35}
\newcommand{\cOneKTruncPct}{94\%}
\newcommand{\cOneKWithinCI}{[$-$0.09, 0.15]}
\newcommand{\cOneKWithinCats}{7}
\newcommand{\cOneKWithinDiff}{0.03}
\newcommand{\coColourFull}{0.38}
\newcommand{\coColourFullCI}{[0.23, 0.53]}
\newcommand{\coColourN}{47}
\newcommand{\coColourStable}{23}
\newcommand{\coCountFull}{0.09}
\newcommand{\coCountFullCI}{[$-$0.09, 0.32]}
\newcommand{\coCountN}{22}

\newcommand{\coObjectFull}{0.86}
\newcommand{\coObjectFullCI}{[0.79, 0.92]}
\newcommand{\coObjectN}{100}
\newcommand{\coObjectStable}{19}
\newcommand{\coSceneFull}{0.60}
\newcommand{\coSceneFullCI}{[0.48, 0.72]}
\newcommand{\coSceneN}{58}
\newcommand{\coSceneStable}{17}
\newcommand{\coTextFull}{0.50}
\newcommand{\coTextFullCI}{[0.28, 0.72]}
\newcommand{\coTextN}{18}
\newcommand{\coTextStable}{30}
\newcommand{\drawFirstLayer}{17}

\newcommand{\faithInsAttn}{0.85}
\newcommand{\faithInsKFour}{95\%}
\newcommand{\faithInsKOne}{52\%}
\newcommand{\faithInsKTwo}{75\%}
\newcommand{\faithInsOurs}{0.97}
\newcommand{\faithInsRand}{0.69}
\newcommand{\faithInsWinPct}{78\%}
\newcommand{\faithObjs}{263}
\newcommand{\faithRandKFour}{53\%}
\newcommand{\faithRandKOne}{18\%}
\newcommand{\faithRandKTwo}{33\%}

\newcommand{\fidRFull}{1.12}
\newcommand{\fidRSixteen}{0.77}
\newcommand{\fidRTwelve}{0.63}
\newcommand{\fidRTwenty}{0.92}

\newcommand{\fidSurMid}{1.01}

\newcommand{\interpFlip}{0.5}
\newcommand{\interpImages}{40}
\newcommand{\interpSeedSd}{0.09}
\newcommand{\interpSeeds}{3}
\newcommand{\interpWidth}{0.3}

\newcommand{\lensDrawFound}{135}
\newcommand{\lensFiftyFound}{69}
\newcommand{\lensPairs}{258}
\newcommand{\lensSayFound}{184}
\newcommand{\lensTenFound}{32}
\newcommand{\llmCfClipCtl}{0.35}
\newcommand{\llmCfClipFull}{0.36}
\newcommand{\llmCfClipMinus}{0.19}

\newcommand{\llmCfSayCtl}{94\%}
\newcommand{\llmCfSayFull}{100\%}
\newcommand{\llmCfSayMinus}{59\%}
\newcommand{\llmCounterN}{444}
\newcommand{\llmPassages}{500}
\newcommand{\llmPopeEighteen}{90\%}
\newcommand{\llmPopeFull}{92\%}
\newcommand{\llmPopeSix}{57\%}
\newcommand{\llmPopeThirty}{92\%}
\newcommand{\llmPopeTwelve}{75\%}
\newcommand{\llmPopeTwentyFour}{92\%}
\newcommand{\llmPopeZero}{55\%}
\newcommand{\llmRenders}{3{,}500}
\newcommand{\llmSayEighteen}{48\%}
\newcommand{\llmSayFull}{76\%}
\newcommand{\llmSaySix}{0\%}
\newcommand{\llmSayThirty}{71\%}
\newcommand{\llmSayTwelve}{4\%}
\newcommand{\llmSayTwentyFour}{61\%}
\newcommand{\llmSayZero}{0\%}
\newcommand{\llmShiftEighteen}{0.07}
\newcommand{\llmShiftFull}{0.11}
\newcommand{\llmShiftSix}{$-$0.00}
\newcommand{\llmShiftThirty}{0.10}
\newcommand{\llmShiftTwelve}{0.01}
\newcommand{\llmShiftTwentyFour}{0.09}
\newcommand{\llmShiftZero}{$-$0.00}

\newcommand{\llmTopEighteen}{10.4\%}
\newcommand{\llmTopFull}{29.2\%}

\newcommand{\llmTopHundFullPct}{57\%}

\newcommand{\llmTopSix}{0.2\%}
\newcommand{\llmTopThirty}{28.0\%}
\newcommand{\llmTopTwelve}{0.2\%}
\newcommand{\llmTopTwentyFour}{19.2\%}
\newcommand{\llmTopZero}{0.0\%}
\newcommand{\llmWinEighteen}{86\%}
\newcommand{\llmWinFull}{94\%}
\newcommand{\llmWinSix}{47\%}
\newcommand{\llmWinThirty}{95\%}
\newcommand{\llmWinTwelve}{50\%}
\newcommand{\llmWinTwentyFour}{92\%}
\newcommand{\llmWinZero}{50\%}

\newcommand{\llmWordTopPct}{62\%}
\newcommand{\mmeCountGainQwen}{0.63}
\newcommand{\mmePairs}{200}
\newcommand{\mmeRows}{
    Qwen3-VL-8B & 0.33 & 0.33 & 0.42 & 0.50 & 0.50 & 0.25 \\
    Qwen3-VL-4B & 0.33 & 0.33 & 0.50 & 0.50 & 0.50 & 0.33 \\
    Qwen2-VL-7B & 0.32 & 0.50 & 0.57 & 0.50 & 0.57 & 0.57 \\
    LLaVA-OV-8B & 0.33 & 0.33 & 0.50 & 0.50 & 0.58 & none \\
    LLaVA-1.6-7B & 0.25 & 0.34 & 0.41 & 0.41 & 0.41 & 0.25 \\
    LLaVA-1.5-7B & 0.25 & 0.34 & 0.34 & 0.41 & 0.41 & 0.34 \\
    LLaVA-1.5-13B & 0.17 & 0.17 & 0.25 & 0.42 & 0.17 & none \\
}
\newcommand{\msEightDgS}{0.40}
\newcommand{\msEightDgSMax}{0.49}
\newcommand{\msEightDgSMin}{0.32}
\newcommand{\msEightDgSSd}{0.05}
\newcommand{\msEightDrawn}{0.61}
\newcommand{\msEightDrawnMax}{0.67}
\newcommand{\msEightDrawnMin}{0.55}
\newcommand{\msEightDrawnSd}{0.03}

\newcommand{\msEightSgD}{0.65}
\newcommand{\msEightSgDMax}{0.73}
\newcommand{\msEightSgDMin}{0.54}
\newcommand{\msEightSgDSd}{0.06}
\newcommand{\msThreeDgS}{0.40}

\newcommand{\msThreeDgSSd}{0.01}
\newcommand{\msThreeDrawn}{0.63}

\newcommand{\msThreeDrawnSd}{0.02}
\newcommand{\msThreeExtraMax}{8\%}
\newcommand{\msThreeLagMax}{4}
\newcommand{\msThreeLagMin}{0}
\newcommand{\msThreeSgD}{0.66}

\newcommand{\msThreeSgDSd}{0.04}
\newcommand{\ncDgSFullCI}{[0.58, 0.70]}
\newcommand{\ncDgSFullFtwo}{0.64}

\newcommand{\ncDrawFullFtwo}{0.60}

\newcommand{\ncHalfDiffCI}{[$-$4, 4]}
\newcommand{\ncImages}{149}
\newcommand{\ncPairs}{422}
\newcommand{\ncSayFullFtwo}{0.65}
\newcommand{\ncSayHalf}{20}
\newcommand{\ncSgDFullFtwo}{0.69}
\newcommand{\probeAucEight}{0.80}
\newcommand{\probeAucFull}{0.86}
\newcommand{\probeAucTwelve}{0.85}
\newcommand{\probeCats}{20}
\newcommand{\probeDepthHalf}{8}
\newcommand{\probeDrawHalf}{20}

\newcommand{\probeFixedDiffEight}{0.02}
\newcommand{\probeFixedHalf}{24}
\newcommand{\probeSayHalf}{20}
\newcommand{\probeTrainN}{400}
\newcommand{\qoneCI}{[0.35, 0.78]}
\newcommand{\qoneRho}{0.59}
\newcommand{\qsixAllMiss}{5}

\newcommand{\qsixN}{43}
\newcommand{\qsixSeedMiss}{33\%}
\newcommand{\readoutJumpShare}{100\%}
\newcommand{\retEighteen}{86\%}
\newcommand{\retTwelve}{50\%}
\newcommand{\retTwentyFour}{100\%}
\newcommand{\robBothDgS}{0.41}

\newcommand{\robBothLag}{1.5}

\newcommand{\robBothSgD}{0.68}
\newcommand{\robLlavaDgS}{0.45}

\newcommand{\robLlavaLag}{1}

\newcommand{\robLlavaSgD}{0.68}
\newcommand{\robQwenDgS}{0.45}

\newcommand{\robQwenLag}{0}

\newcommand{\robQwenSgD}{0.63}
\newcommand{\robVoneDgS}{0.41}

\newcommand{\robVoneLag}{1}

\newcommand{\robVoneSgD}{0.70}
\newcommand{\sayFirstLayer}{16}
\newcommand{\sdDrawAfter}{56\%}
\newcommand{\sdDrawBefore}{40\%}
\newcommand{\sdDrawGivenSayFull}{41\%}

\newcommand{\sdDrawnFull}{60\%}
\newcommand{\sdDrawnTwelve}{18\%}
\newcommand{\sdDrawnTwenty}{37\%}
\newcommand{\sdFirstLag}{1}

\newcommand{\sdNonsourceSaidMax}{9\%}

\newcommand{\sdSaidFull}{93\%}
\newcommand{\sdSaidTwelve}{26\%}
\newcommand{\sdSaidTwenty}{62\%}

\newcommand{\shiftBlur}{6}
\newcommand{\shiftSeed}{2}
\newcommand{\stateHalfLayer}{17}
\newcommand{\stateJumpShare}{12\%}
\newcommand{\stateJumpShareP}{15\%}
\newcommand{\valBothAcc}{0.94}
\newcommand{\valBothPrec}{0.89}
\newcommand{\valBothRec}{0.96}
\newcommand{\valHumAccMax}{0.94}
\newcommand{\valHumAccMin}{0.88}
\newcommand{\valHumAgreeAll}{70}
\newcommand{\valHumAgreePct}{98\%}
\newcommand{\valHumAgreeUnamb}{57}
\newcommand{\valHumBothUnamb}{58}
\newcommand{\valHumPrecMax}{0.90}
\newcommand{\valHumPrecMin}{0.80}
\newcommand{\valHumRec}{0.97}
\newcommand{\valHumUnambN}{66}
\newcommand{\valLlavaAcc}{0.93}
\newcommand{\valLlavaPrec}{0.83}
\newcommand{\valLlavaRec}{1.00}
\newcommand{\valN}{67}
\newcommand{\valNall}{80}
\newcommand{\valQwenAcc}{0.85}
\newcommand{\valQwenPrec}{0.72}
\newcommand{\valQwenRec}{0.96}
\newcommand{\valVoneAcc}{0.93}
\newcommand{\valVonePrec}{0.83}
\newcommand{\valVoneRec}{1.00}
\newcommand{\winEarlyDrop}{0.07}
\newcommand{\winLateDrop}{0.80}
\newcommand{\winPeakDrop}{2.50}
\newcommand{\winZeroDrop}{$-$0.05}
\newcommand{\xferEightFull}{0.60}
\newcommand{\xferFourFull}{0.68}
\newcommand{\xferFourRho}{0.73}
\newcommand{\xferNativeTop}{48/48}
\newcommand{\xferQwenEightTop}{48/48}

\newcommand{\ziDiagDrawnFull}{24\%}
\newcommand{\ziDiagExtraSaid}{4\%}

\newcommand{\ziDiagSayGivenDraw}{74\%}

\newcommand{\ziDirectDrawnFull}{13\%}
\newcommand{\ziDirectExtraSaid}{3\%}

\newcommand{\ziDirectSayGivenDraw}{85\%}

\title{Paintscope: Every Layer Holds a Picture}
\author{%
  Gong Cheng$^{1}$, Minfeng Qi$^{1}$, ZhengHao Fang$^{1}$, Congcong Zhu$^{1}$, Tianqing Zhu$^{1}$, Wanlei Zhou$^{1}$\\[2pt]
  \normalsize $^{1}$City University of Macau (cityu.edu.mo)%
}
\date{}

\begin{document}
\maketitle
\begin{abstract}
Existing interpretability tools inspect vision-language models (VLMs) only through pre-selected labels or text projections, leaving sub-verbal visual representations unseen.
Leveraging image generators that share weights with VLM backbones, we introduce Paintscope, a training-free framework that restricts source attention to the first $l$ layers while running remaining layers normally on the final-layer manifold.
Without receiving input pixels, the generator paints what the model has extracted by depth $l$ alongside the language head's verbal description, exposing the generator's default prior at $l{=}0$.
Drawing and naming emerge together at middle depths: \cOneKSgDFullPct{} of painted source objects are named in complete descriptions, while Paintscope also recovers unmentioned ground-truth objects and spatial layouts missed by caption-to-image baselines.
Across eight VLMs, reading follows a coarse-to-fine trend from scene gist and objects to colour and text, qualified by resolution and connector limits, while smooth state trajectories produce abrupt subject flips once visual evidence overtakes the default prior.
Finally, applying the same mask to individual regions or words localises their causal role in both description and picture.
\end{abstract}

\section{Introduction}
\label{sec:intro}

To answer questions about an image, a vision-language model (VLM) transfers visual evidence into its text representations across successive transformer blocks~\cite{kaduri2025whats,zhang2025crossmodal}.
The intermediate layers carrying this transfer govern when visual concepts become accessible to downstream decoding heads, as well as where object hallucinations and premature safety refusals take hold~\cite{jiang2025devils,jiang2025interpreting}.
Understanding how an internal representation evolves from a blind prior into an image-grounded scene is thus fundamental to interpreting multimodal reasoning.
However, because these representations are high-dimensional and sub-verbal, tracing their evolution requires an open-ended readout capable of visualising what the model has actually absorbed.

Existing interpretability techniques cannot directly render the visual content held within intermediate hidden states.
Attention maps~\cite{neo2025interpreting} and attribution methods~\cite{stan2024lvlminterpret,li2025tam,chen2026eagle} highlight input locations rather than extracted content.
Linear probes~\cite{alain2016probes} and vocabulary projections~\cite{nostalgebraist2020logitlens,belrose2023tunedlens} test only for concepts pre-selected in advance.
Similarly, text-based readouts like Patchscopes~\cite{ghandeharioun2024patchscopes} and SelfIE~\cite{chen2024selfie} project states into verbal descriptions, necessarily filtering out visual nuances that language heads omit.
While Diffusion Lens~\cite{toker2024diffusionlens} feeds mid-layer representations directly into an image generator, doing so pushes features off their trained manifold and conflates model content with generator priors.
Meanwhile, training a new pixel decoder introduces external priors that can hallucinate details absent from the underlying representation.

An ideal visual readout must satisfy two properties: it must operate strictly on the final-layer representation manifold, and it must separate the generator's default prior from genuine visual evidence.
We observe that modern diffusion generators conditioned on VLM text encoders~\cite{qwenimage2025,team2025zimage} provide an in-distribution, native decoder to pixels, which we term the \emph{painter}.
Crucially, if we allow cross-modal attention only up to layer $l$ and run all remaining layers normally, the resulting representations remain on the expected final-layer manifold without any training.
Moreover, because this state feeds the VLM's language head and painter simultaneously, the zero-depth ($l{=}0$) readout explicitly measures the generator's default prior, enabling every painted object to be cross-audited against the model's verbal output.

Building on this insight, we introduce Paintscope, a training-free framework that renders what a VLM or language model has extracted by each depth into paired pictures and descriptions (\cref{fig:teaser}).
Paintscope controls how deeply the model reads a chosen source subset before blocking attention, letting all layers run their full forward pass.
The final representation is decoded in parallel by the painter and language head, with zero pixel inputs or image latents given to the generator.
By targeting the entire input, specific spatial regions, or individual words, Paintscope unifies layerwise visual inspection, spatial attribution, and counterfactual editing in a single principled framework.

Experiments across eight VLMs, pure-text Qwen3-8B, and two image generators show that Paintscope provides a faithful visual readout of internal reading dynamics.
First, drawing and naming emerge synchronously at the same middle layers, where \cOneKSgDFullPct{} of painted source objects are explicitly named in complete descriptions.
Crucially, Paintscope recovers unmentioned ground-truth objects ($9.6\times$ above baseline) and preserves spatial layouts that standard caption-to-image pipelines miss.
Second, reading follows a shared coarse-to-fine trend where scene gist and objects arrive before colour and written text, while revealing model-specific exceptions governed by connector bottlenecks and resolution.
On MM-SafetyBench~\cite{liu2024mmsb}, this dynamic allows the model to refuse harmful prompts 16 layers before reading printed text.
Third, while internal states evolve smoothly, rendered images transition abruptly once evidence surpasses the default prior.
Finally, restricting attention to a single causal patch recovers over half of an object's evidence, and blocking an object word in a pure-text LLM eliminates that entity from both text and rendered imagery.

Our contributions are as follows:
\begin{itemize}\setlength{\itemsep}{1pt}\setlength{\parskip}{0pt}\setlength{\topsep}{2pt}
  \item \textbf{Paintscope} (\cref{sec:method}): a training-free framework pairing a VLM or LLM with a weight-sharing generator to visually decode representations at each depth, region, or word.
  \item \textbf{Faithfulness and baseline comparisons} (\cref{sec:rq1,sec:rq2}): a dual say-and-draw evaluation and caption-to-image comparison demonstrating that Paintscope recovers sub-verbal visual evidence while explaining abrupt subject flips from smooth trajectories.
  \item \textbf{Cross-model reading trends and causal attribution} (\cref{sec:rq3,sec:rq4,sec:rq5}): an empirical study across eight VLMs and pure-text Qwen3-8B revealing shared reading progressions, architectural exceptions, spatial attribution, and safety refusal timing.
\end{itemize}

\section{Related work}
\label{sec:related}

\paragraph{Generators that decode model states.}
Vision-language models attach image encoders to language models~\cite{alayrac2022flamingo,li2023blip2,liu2023llava,liu2023llava15,bai2025qwen25vl}.
Several text-to-image generators condition their transformer on the hidden states of such a model~\cite{rombach2022ldm,peebles2023dit,esser2024sd3,saharia2022imagen,qwenimage2025,kandinsky5_2025}, and unified systems reuse a multimodal LLM as the conditioning encoder~\cite{pan2025metaqueries,chen2025blip3o}.
Earlier work turns representations into images by optimising an input for a unit or a layer~\cite{olah2017featurevis,bau2017dissection} or by fitting a decoder that inverts image features or CLIP embeddings~\cite{mahendran2015inverting,dosovitskiy2016inverting,ramesh2022unclip}.
Closest to ours, Diffusion Lens~\cite{toker2024diffusionlens} also uses the encoder's own generator, but it renders intermediate states of a text encoder to interpret a prompt encoding.
We instead block attention between tokens while the model still runs every layer, read the \emph{final} state of a VLM that sees an image (or of a text-only LLM given a passage), read the same state in words, and apply the block to single regions and words as a causal probe across eight models.
Our \emph{painter} is simply the generator that reads these states; it is unrelated to Painter~\cite{wang2023painter}, a generalist model that casts the outputs of vision tasks as images, and to the analogy of Sun \etal~\cite{sun2025painters}, who describe transformer layers themselves as painters.
Our map from a sibling model into the painter is a stitch~\cite{lenc2015equivariance,bansal2021stitching} in the sense of representation-similarity work~\cite{kornblith2019cka,moschella2023relative}.
That siblings agree at all is consistent with representational convergence~\cite{huh2024platonic}, helped by the painter's input stage downweighting the massive activations~\cite{sun2024massive,xiao2024sinks} where they differ.

\paragraph{Where image information enters a VLM.}
Kaduri \etal~\cite{kaduri2025whats} block attention from text to image tokens and find that text gathers global image information mainly in the middle layers.
Zhang \etal~\cite{zhang2025crossmodal} trace two stages of image-to-question flow, and Neo \etal~\cite{neo2025interpreting} show that object information is localised in image tokens and read out at the last positions.
Wang \etal~\cite{wang2025knowledge} find stages of fast change, stability and late change in token probabilities across layers, and Jiang \etal~\cite{jiang2025devils} locate the visual processing that matters for hallucination in the middle layers.
Caption and VQA evaluations measure object hallucination~\cite{rohrbach2018chair,li2023pope,neuhaus2025repope}, Tong \etal~\cite{tong2024eyes} show visual shortcomings shared across CLIP-based VLMs, and An \etal~\cite{an2026omnimodal} find that representations of non-text inputs align poorly with the response tokens; our count results fit this pattern.
We use the same kind of attention block~\cite{geva2023knockout,meng2022rome} and read its result with a picture, which tests a different part of what the model knows.

\paragraph{Attribution and hidden-state readouts.}
Attribution methods ask which image regions drive an output token: LVLM-Interpret~\cite{stan2024lvlminterpret} shows attention and relevancy maps, TAM~\cite{li2025tam} removes the influence of earlier tokens from activation maps, and EAGLE~\cite{chen2026eagle} searches for the smallest set of regions that keeps a token.
These methods explain the output in terms of the input; our region block also measures when a region's evidence is read and renders what a single region contributes.
Linear probes predict labels from intermediate states~\cite{alain2016probes}, the logit lens~\cite{nostalgebraist2020logitlens} and tuned lens~\cite{belrose2023tunedlens} decode states into vocabulary, Jiang \etal~\cite{jiang2025interpreting} use this on image features to find hallucinated objects, and Zhang \etal~\cite{zhang2025icr} detect hallucinations from which module drives each residual-stream update.
Patchscopes~\cite{ghandeharioun2024patchscopes} and SelfIE~\cite{chen2024selfie} let the model describe its own states in text; our say channel is of this kind, and the draw channel uses a second reader trained on these states.

\section{Paintscope}
\label{sec:method}

\begin{figure*}[t]
  \centering
  \includegraphics[width=0.95\linewidth]{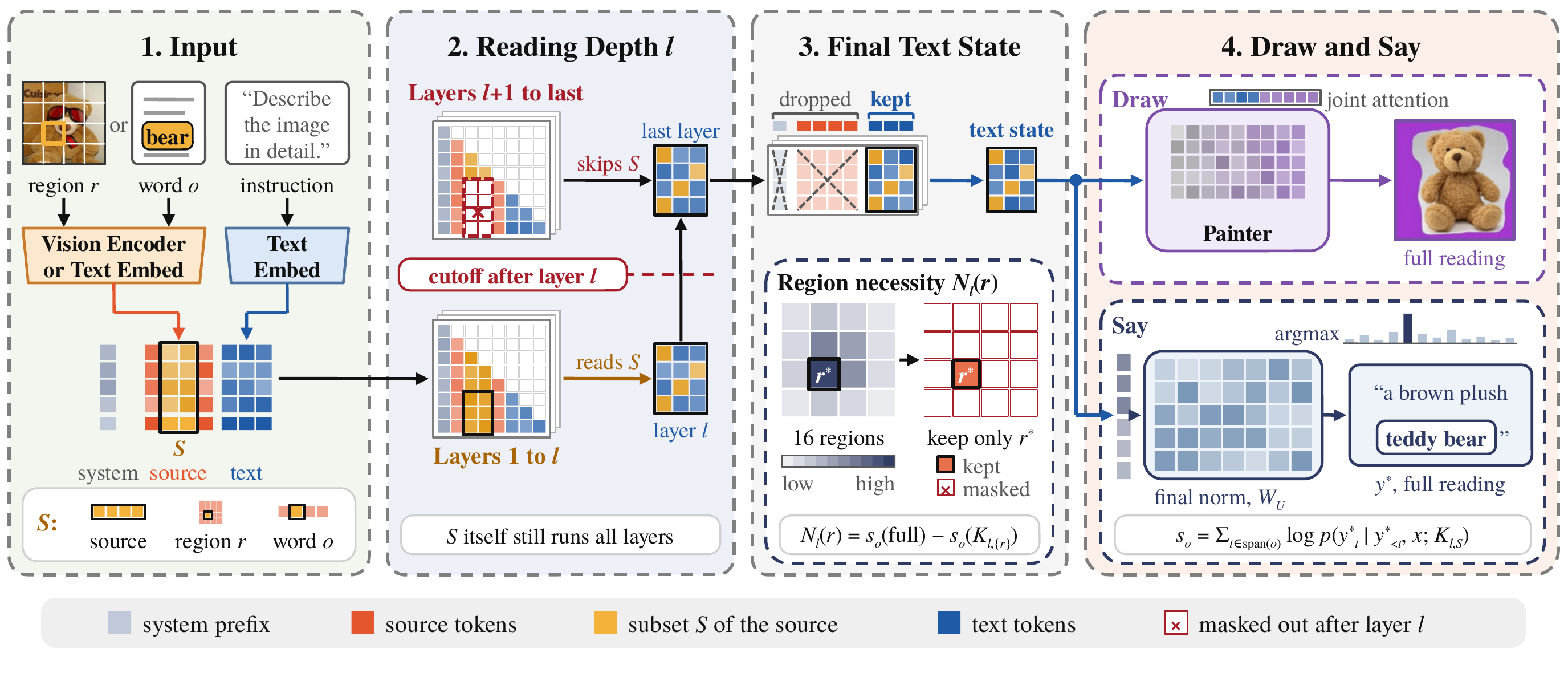}
  \caption{\textbf{One attention block serves all readouts.}
  Non-blocked tokens read a chosen source subset $S$ (the full image or passage, a spatial region $r$, or an object word) within the first $l$ layers and are blocked in layers $m > l$; the final representation feeds both the painter and the language head.}
  \label{fig:method}
  \vspace{-12pt}
\end{figure*}

Paintscope inspects what a vision-language or language model has extracted from its input by the end of layer $l$ without training an auxiliary decoder or projecting intermediate representations out of distribution.
Specifically, it controls when non-blocked tokens may attend to a chosen subset of source tokens and decodes the resulting final-layer state through both an image generator and the language-model head (\cref{fig:method}).

\subsection{Source-Selective Attention Knockout}
\label{sec:knockout}

Consider an $L$-layer transformer decoder operating on a sequence partitioned into source tokens $I_{\mathrm{src}}$ (visual tokens of an image or tokens of a text passage) and target tokens $I_{\mathrm{tgt}}$ (the instruction prompt and any generated continuation).
Given a reading depth $l \in \{0, \dots, L\}$ and a source subset $S \subseteq I_{\mathrm{src}}$, we modify the additive attention mask at layer $m \in \{1, \dots, L\}$ between query position $i$ and key position $j$:
\begin{equation}
  \tilde{M}_{i,j}^{(m)}(l, S) =
  \begin{cases}
    -\infty, & m > l \;\text{and}\; i \notin S,\; j \in S, \\
    M_{i,j}, & \text{otherwise},
  \end{cases}
  \label{eq:mask}
\end{equation}
where $M_{i,j}$ is the standard causal mask.
At layers $m > l$, every query outside $S$ (both target tokens $I_{\mathrm{tgt}}$ and any unmasked source tokens $I_{\mathrm{src}} \setminus S$) is blocked from attending to keys in $S$.
Blocking $I_{\mathrm{src}} \setminus S$ alongside $I_{\mathrm{tgt}}$ is critical when $S \subsetneq I_{\mathrm{src}}$ is a local region or word because it prevents two-hop leakage $S \to I_{\mathrm{src}} \setminus S \to I_{\mathrm{tgt}}$ after layer $l$.
Thus, information from $S$ can enter the rest of the sequence in the decoder only within the first $l$ layers, whereas pre-decoder vision-encoder context is analysed separately in \cref{sec:rq3}.
Running the full $L$-layer forward pass under $\tilde{M}(l, S)$ produces the final hidden states before output normalisation, $H(l, S) = \{h_t^{(L)}(l, S)\}_{t \in I_{\mathrm{tgt}}}$.
Because the network completes all $L$ layers, $H(l, S)$ remains in the final representation space expected by downstream heads, while its decoder-level dependence on $S$ comes from the first $l$ layers.
Setting $S = I_{\mathrm{src}}$ controls global reading depth: at $l{=}0$ the target tokens never see the source, yielding an input-invariant blind state $H(0, I_{\mathrm{src}})$, whereas $l{=}L$ recovers normal full reading $H(L, \emptyset)$.

\subsection{Dual Generative Readouts: Draw and Say}
\label{sec:readouts}

Whenever an image generator conditions on late text states of a VLM or LLM backbone, the final state $H(l, S)$ can be decoded in parallel into a picture and a text description:
\begin{equation}
  \hat{I}(l, S) = G_{\mathrm{img}}\big(\tilde{H}(l, S),\, z\big), \quad
  \hat{y}(l, S) = G_{\mathrm{txt}}\big(H(l, S)\big),
  \label{eq:readouts}
\end{equation}
where $\tilde{H}(l, S)$ strips the fixed system prefix and applies any cross-model alignment, $G_{\mathrm{img}}$ is the diffusion transformer evaluated with a fixed per-item noise seed $z$, and $G_{\mathrm{txt}}$ is the autoregressive language-model head under greedy decoding.
Because the text encoder of Qwen-Image-2.1 is Qwen3-VL-8B-Instruct itself, $\tilde{H}(l, S)$ requires no projection for that pair; the same painter also reads pure-text Qwen3-8B states directly, reads Qwen3-VL-4B states through a fitted linear map, and a second generator, Z-Image~\cite{team2025zimage}, reads Qwen3-VL-4B states via per-dimension moment matching.
In each pairing, $G_{\mathrm{img}}$ receives no input pixels and no image latents, and for every $(l, S)$ the states given to $G_{\mathrm{img}}$ and $G_{\mathrm{txt}}$ come from the same forward pass.

\subsection{Spatial Attribution and Counterfactuals}
\label{sec:attribution}

Restricting attention to a subset $S \subset I_{\mathrm{src}}$ transforms \cref{eq:mask} from a global depth probe into a fine-grained causal microscope over image patches or text words.
For any target object $o$ mentioned in the description, we evaluate its evidence $s_o(l, S)$ as the teacher-forced log-probability on the object's token span under mask $\tilde{M}(l, S)$.

To localise spatial evidence, we partition the visual token grid into a $4 \times 4$ array of 16 regions $r \in \{1, \dots, 16\}$ and inspect two complementary causal properties:
\textbf{Causal necessity} evaluates the evidence drop when blocking a single region $r$ after layer $l$, defined as $N_l(r) = s_o(\text{full}) - s_o(l, \{r\})$.
Region $r$ finishes reading once its remaining necessity falls below half of its initial value, $N_l(r) \le 0.5\,N_0(r)$.
\textbf{Spatial sufficiency} ranks regions by their total contribution $N_0(r)$ and retains only the top-$k$ regions from layer $0$ (blocking all others), tracking the recovered score fraction $R_o(k)$.
Passing the representation formed by solely the primary region $r^* = \arg\max_r N_0(r)$ to the painter directly renders an isolated picture of the target object.

In pure-text language models, setting $S$ to the token occurrences of an object word blocks attention to that concept from layer $0$.
This yields a word-level counterfactual representation that can be jointly audited through text descriptions and rendered imagery.

\section{Observations and Experiments}
\label{sec:experiments}

We evaluate all four visual-readout pairings (Qwen3-VL-8B, Qwen3-8B, and linearly mapped Qwen3-VL-4B with Qwen-Image-2.1, plus Qwen3-VL-4B with Z-Image~\cite{team2025zimage}) alongside text and question-answering readouts across eight VLMs (Qwen3-VL-8B/4B~\cite{qwen3vl2025}, Qwen2-VL-7B~\cite{wang2024qwen2vl}, LLaVA-OneVision-8B~\cite{llavaov15_2025}, LLaVA-1.6-7B, LLaVA-1.5-7B/13B~\cite{liu2023llava15}, and InstructBLIP-7B~\cite{dai2023instructblip}) and pure-text Qwen3-8B~\cite{qwen3_2025}.
Each COCO~\cite{lin2014coco} image is indexed by its ground-truth categories after excluding the default-prior classes at $l{=}0$; an object is \emph{said} when named in the description and \emph{drawn} when detected by a VLM judge (sample sizes, intervals, and judge checks are in \cref{sec:app_setup,sec:suppjudges}).
Each subsection answers one research question and closes with the insight it supports.

\subsection{Pictures Track the Model's Reading}
\label{sec:rq1}

\begin{figure*}[t]
  \centering
  \includegraphics[width=0.87\linewidth]{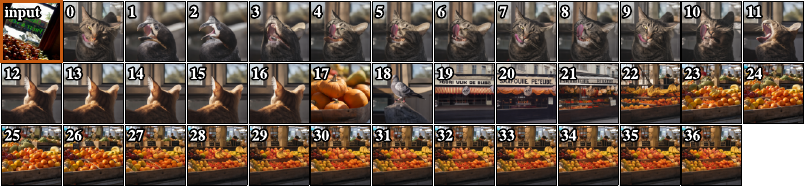}
  \caption{\textbf{Painted subjects switch from the default prior to input in the middle layers} (depths $l{=}0$--$36$, fixed seed).}
  \label{fig:all_layers}
  \vspace{-11pt}
\end{figure*}

\begin{figure}[t]
  \centering
  \includegraphics[width=0.85\linewidth]{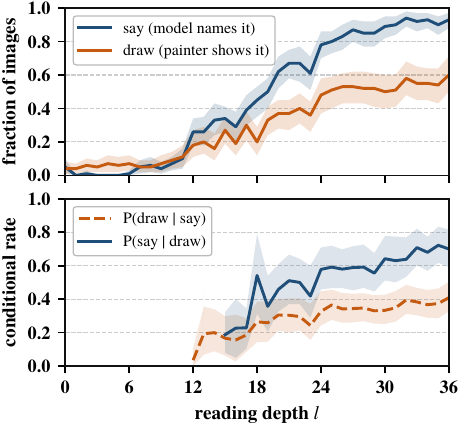}
  \caption{\textbf{Drawing rises with naming as a faithful subset.}
  Top: object naming (blue) and drawing (orange) rates across depths.
  Bottom: named objects drawn (dashed) and the converse (solid).}
  \label{fig:say_draw}
  \vspace{-12pt}
\end{figure}

\begin{figure*}[t]
  \centering
  \includegraphics[width=0.87\linewidth]{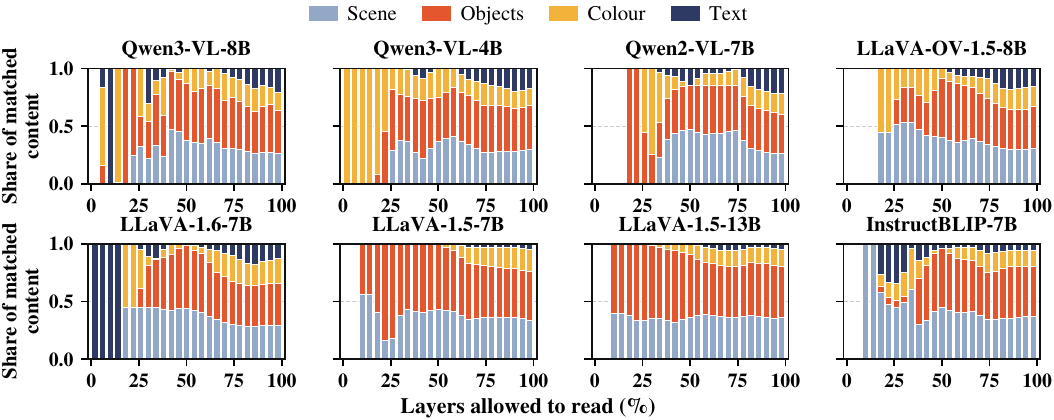}
  \caption{\textbf{Across eight VLMs, scene and objects generally enter before colour and text, with model-specific exceptions.}
  Share of matched content at each depth; each column distributes the positive match advantage over a mismatched reference among the four kinds.}
  \label{fig:xfamily}
  \vspace{-11pt}
\end{figure*}

Because the painter is a generative model with its own image prior, a rendered picture could reflect that prior rather than what the VLM has read from the input.
\textbf{RQ1:} \emph{Does the painted picture follow the model's reading across layers?}

We compare what the model says and what the painter draws from the same state at every depth (\cref{fig:all_layers,fig:say_draw}).
At $l{=}0$ the text never sees the image, so the state and both outputs are identical for every input (\cref{fig:teaser}).
Up to layer 11 the picture stays near the painter's default image and the description matches a mismatched reference as often as its own.
Both channels turn on at layer 12: the model names a ground-truth object in \sdSaidTwelve{} of cases at layer 12, \sdSaidTwenty{} at layer 20, and \sdSaidFull{} after full reading, while the painter shows one in \sdDrawnTwelve{}, \sdDrawnTwenty{}, and \sdDrawnFull{} at the same depths (\cref{fig:say_draw}).
Tracking the first layer at which each object is named and drawn shows a median lag of \sdFirstLag{} layer: drawing is later in \sdDrawAfter{} of pairs and earlier in \sdDrawBefore{}, with zero lag on out-of-domain NoCaps~\cite{agrawal2019nocaps} images where both reach half-maximum at layer \ncSayHalf{}.

Why do the pictures in \cref{fig:all_layers} appear to jump in a few middle layers instead of morphing gradually?
Direct probes on the same states explain the transition: linear probes separate objects already at layer 8 (mean ROC-AUC \probeAucEight{} versus \probeAucFull{} at full reading), a probe trained only on full-reading states reaches half-maximum at layer \probeFixedHalf{} alongside saying and drawing (\probeSayHalf{}), and a logit lens~\cite{nostalgebraist2020logitlens} recovers almost none.
Meanwhile, the hidden state evolves smoothly: its largest single-layer step is a median of \stateJumpShare{} of the total trajectory against \readoutJumpShare{} for per-image naming and drawing, and the trajectory passes its midpoint at layer \stateHalfLayer{}, right where objects are first named and drawn.
Linearly interpolating between the blind and full states, $h_\alpha = (1{-}\alpha) h_0 + \alpha h_{36}$, flips the painted subject within one or two $\Delta\alpha{=}0.1$ steps near $\alpha{=}\interpFlip$: image evidence accumulates gradually, and the painter switches subjects once that evidence overtakes its default prior.

\begin{insight}
\insighttitle Drawing and naming begin at the same depth: the state evolves smoothly while the generative readers switch once image evidence overtakes the default prior.
\end{insight}

\subsection{The Painted Picture Is a Faithful Subset}
\label{sec:rq2}

\begin{figure*}[t]
  \centering
  \begin{minipage}[t]{0.48\linewidth}
    \centering
    \includegraphics[width=0.87\linewidth]{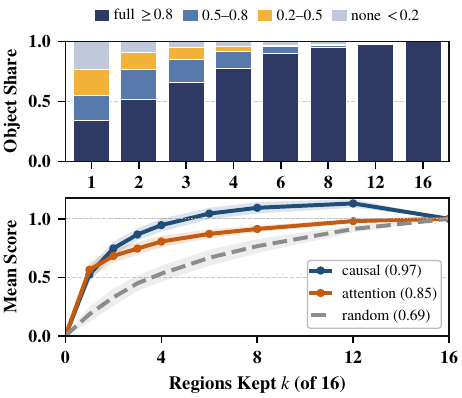}\\[-1pt]
    {\small (a) Where: keeping the top $k$ regions}
  \end{minipage}\hfill
  \begin{minipage}[t]{0.48\linewidth}
    \centering
    \includegraphics[width=0.87\linewidth]{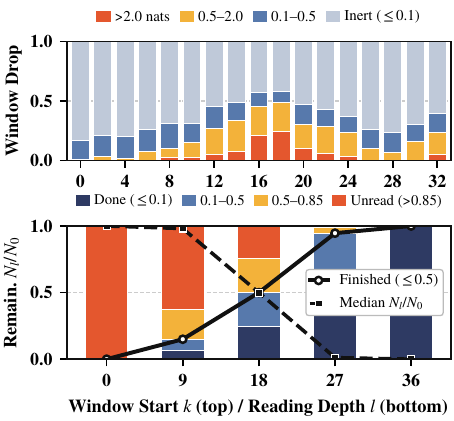}\\[-1pt]
    {\small (b) When: window blocks and completion depth}
  \end{minipage}
  \caption{\textbf{One $1/16$ region carries most of an object's evidence, and it is read in layers 14--24.}
  (a) Recovery-tier share (top) and mean recovered score (bottom) when keeping the top $k$ causal regions.
  (b) Score-drop share for 4-layer window blocks (top) and primary-region remaining necessity $N_l(r^*)/N_0(r^*)$ across depths (bottom).}
  \label{fig:region}
  \vspace{-12pt}
\end{figure*}

Even if drawing starts at the right depth, a single picture cannot depict every detail in a long description, and the generator adds background details of its own.
\textbf{RQ2:} \emph{How much of the model's knowledge does the picture show, and where does the extra content come from?}

We measure conditional overlap between named and drawn objects across depths (\cref{fig:say_draw}, bottom) and compare against a caption-to-image baseline (\textsc{Caption$\to$T2I}) that feeds the generated description back into the same painter under its native text prompt (\cref{sec:suppscale}).
After full reading, the painter draws \sdDrawGivenSayFull{} of named objects, while \cOneKSgDFullPct{} of painted source objects are explicitly named in the complete description.
When the model first generates an extended description and \textsc{Caption$\to$T2I} re-encodes that text, object recall increases from $17.5\%$ to $31.8\%$ at layer 20 and from $29.2\%$ to $53.6\%$ at layer 36, because autoregressive decoding expands the compact prefill state into a multi-sentence inventory of objects.

What does direct state painting offer beyond \textsc{Caption$\to$T2I}?
First, Paintscope operates in a single forward pass directly on the prefill state, reading what is linearly accessible before any autoregressive token is decoded.
Second, Paintscope draws ground-truth objects that the text description completely omits.
On COCO-1000, $14.0\%$ of painted source objects are never mentioned in the text.
When present in the input, unmentioned objects are painted in $15.5\%$ of cases compared to a $1.6\%$ baseline when absent ($9.6\times$ baseline, well above scene co-occurrence controls).
For example, unmentioned \emph{tv} is rendered in $40.9\%$ of images (versus $0.8\%$ when absent) and \emph{car} in $30.3\%$ (versus $2.7\%$).
At layer 20, nearly half (\cMidNotSaidGivenDrawnPct{}) of the painted source objects have not yet been named, and Paintscope uncovers unmentioned objects that \textsc{Caption$\to$T2I} entirely misses (\cref{sec:suppscale}).
For painted objects absent from the input image, the model names at most \sdNonsourceSaidMax{} at any depth; these extras trace to the seed-specific $l{=}0$ default image, and curves across seeds and judge rules remain stable.
Finally, the picture tracks recognised content rather than raw pixels: blurring the input never yields a blurred picture, and on preference-optimised noise (\emph{euphorics}~\cite{ren2026wellbeing}) the painter renders the ornate subject the model reports (\cref{sec:suppeuph}).

\begin{insight}
\insighttitle The picture is a single-pass readout of the prefill state: while \textsc{Caption$\to$T2I} unpacks more objects across 160 decoded tokens, Paintscope exposes pre-verbal states and paints unmentioned source objects $9.6\times$ above baseline.
\end{insight}

\subsection{Reading Order: Shared Trend and Model Exceptions}
\label{sec:rq3}

\begin{figure}[t]
  \centering
  \includegraphics[width=0.85\linewidth]{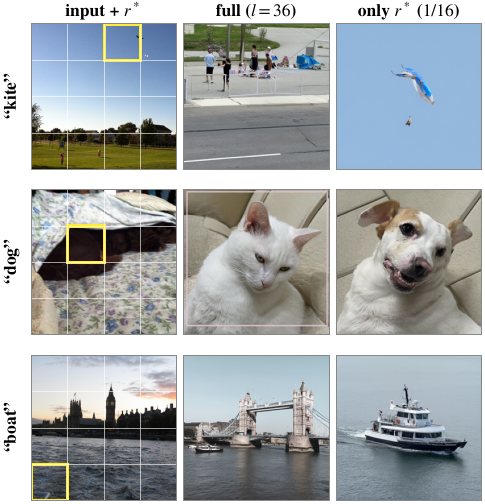}
  \caption{\textbf{Reading a single $1/16$ region isolates objects that full-image rendering omits.}
  Source with primary region $r^*$ (yellow box), full-image render, and $r^*$-only render.}
  \label{fig:region_pictures}
  \vspace{-12pt}
\end{figure}

\begin{figure*}[t]
  \centering
  \includegraphics[width=0.92\linewidth]{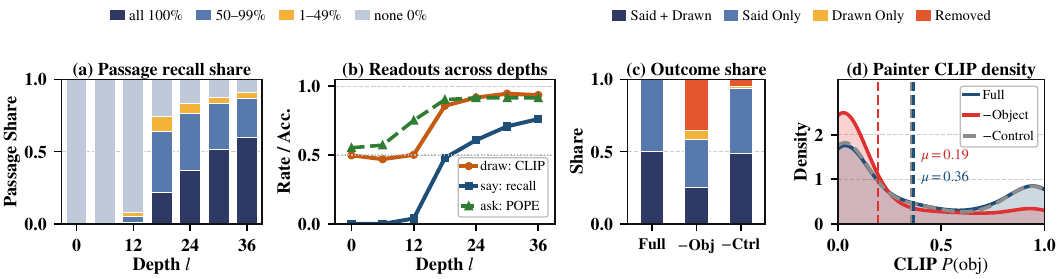}
  \caption{\textbf{Pure-text Qwen3-8B reads a passage in the same middle layers, and blocking a word suppresses its object.}
  (a) Per-passage object-recall share across depths.
  (b) Painting, naming and text-POPE readouts across depths.
  (c) Joint say/draw outcome share after blocking the object word or as many control words.
  (d) Painter CLIP $P(\mathrm{obj})$ density under the same blocks.}
  \label{fig:llm}
  \vspace{-12pt}
\end{figure*}

Knowing that the state becomes readable in the middle layers leaves open what kinds of visual content enter first, whether that order is rigid across architectures, which image regions supply the evidence, and whether blocked regions leak through other tokens.
\textbf{RQ3:} \emph{In what order, and from which regions and layers, does the model read an image?}

We first track when five content types enter the descriptions by comparing match rates against the image's own references minus mismatched references.
By the first depth that stays above half of the full-reading gain, Qwen3-VL-8B reaches scene words at layer \coSceneStable{}, objects at \coObjectStable{}, colour at \coColourStable{}, and written text at \coTextStable{}, while number words stay near chance~\cite{tong2024eyes}.
This gap between scene and text has a direct behavioural consequence on MM-SafetyBench~\cite{liu2024mmsb}: the model reaches half-maximum refusal at layer 16, 16 layers before it can transcribe the printed harmful phrase at layer 32.
Repeating the description test across all eight VLMs reveals a shared coarse-to-fine trend alongside clear model-specific exceptions (\cref{fig:xfamily,fig:supp_content_depth_full} and \cref{sec:app_content}).
In the shared trend, scene and object words arrive by mid-depth ($0.33$--$0.58$ of total depth), colour follows in the middle-to-late layers ($0.50$--$0.82$), and written text enters last ($0.67$--$0.83$).
Three systematic exceptions qualify this trend and point to architectural causes.
First, scene and object arrival tie in four models (LLaVA-OV-8B at $0.58$, LLaVA-1.6-7B and InstructBLIP-7B at $0.50$, LLaVA-1.5-7B at $0.41$) and invert in LLaVA-1.5-13B (objects at $0.33$ before scene at $0.42$), while colour ties with scene ahead of objects in Qwen3-VL-4B ($0.50$ versus $0.58$), where DeepStack injects multi-level visual features into early decoder layers.
Second, written text never crosses the 15-point advantage threshold in LLaVA-1.5-7B/13B or InstructBLIP-7B, whose fixed $336\text{px}$ grids or 32-token Q-Former bottleneck lose small glyphs that dynamic high-resolution tiling (LLaVA-1.6, LLaVA-OV, Qwen2/3-VL) preserves.
Third, count words stay near chance in free descriptions across all eight models because captioning omits explicit numbers unless prompted, whereas on MME~\cite{fu2025mme} yes/no pairs across seven models count questions resolve by mid-depth ($0.42$--$0.58$ relative depth, matching scene at $0.31$--$0.44$ and position at $0.39$--$0.67$).

To locate where and when an individual object is read, we partition the image into a $4\times 4$ grid, rank the 16 regions by full-depth causal necessity $N_0(r)$, and block all image tokens except the top $k$ regions (\cref{fig:region}a).
Keeping a single $1/16$ region ($k{=}1$) already recovers \faithInsKOne{} of the object-word score gain, two regions recover \faithInsKTwo{}, and four regions recover \faithInsKFour{}, against \faithRandKOne{}, \faithRandKTwo{}, and \faithRandKFour{} for random regions.
The insertion AUC is \faithInsOurs{} for causal ranking, outperforming attention-weight ranking (\faithInsAttn{}, winning on \faithInsWinPct{} of objects) and random selection (\faithInsRand{}).
Passing the state from the single best region $r^*$ to the painter turns sufficiency into a counterfactual picture (\cref{fig:region_pictures}).
Where full-image rendering draws a dominant competing element (a park tent instead of the kite, a cat instead of the dog, or Tower Bridge instead of the boat), restricting attention to $r^*$ makes the painter draw the kite, dog, or boat on its own.

When does the model finish reading that region, and can information from a blocked region $r^*$ leak to the text through intermediate tokens?
Blocking $r^*$ from depth $l$ onward (\cref{fig:region}b, bottom) shows that the median unread fraction falls from \attRemNine{} at layer 9 to \attRemEighteen{} at layer 18 and \attRemTwentySeven{} by layer 27.
Sliding 4-layer window blocks $[k, k{+}4)$ over all 36 layers (\cref{fig:region}b, top) pinpoint the same band: early layers $k < 8$ are nearly inert, and damage peaks in $[18, 22)$, coinciding with the layer \attnBand{} attention peak.

To test whether a region blocked at $l{=}0$ leaks through unmasked tokens, we decompose the residual evidence into four channels (\cref{sec:app_content}).
First, most objects ($93.2\%$) span multiple grid cells; masking all tokens across the ground-truth bounding box cuts the median residual from $0.87$ to $0.36$, demonstrating that unmasked cells directly contain parts of the object.
Second, pixel-greying the bounding box before the vision encoder removes ViT patch mixing, dropping the median residual to $-0.12$.
Finally, our bidirectional mask prevents two-hop decoder relay through unmasked tokens, and allowing early reading through layer 9 introduces negligible information ($+0.0001$ median), confirming that blocked regions do not leak via intermediate tokens.

\begin{insight}
\insighttitle Scene and objects generally precede colour and text, with resolution- and connector-driven exceptions; one $1/16$ region supplies over half of an object's evidence in layers 14--24, and single-cell residuals stem from multi-cell extent and ViT mixing rather than decoder relay.
\end{insight}

\subsection{Pure-Text LLMs Share the Same Schedule}
\label{sec:rq4}

\begin{figure}[t]
  \centering
  \includegraphics[width=0.90\linewidth]{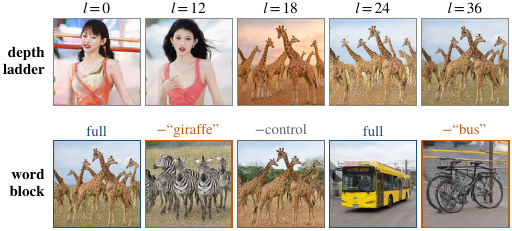}
  \caption{\textbf{Qwen3-8B states can be painted across depths and edited by blocking a word.}
  Top: depth ladder for giraffes and zebras.
  Bottom: blocking ``giraffe'' leaves the zebras; blocking ``bus'' leaves a bicycle.}
  \label{fig:llm_pictures}
  \vspace{-12pt}
\end{figure}

Nothing in the Paintscope block is specific to pixels: if middle-layer reading is a property of the language backbone, a pure-text LLM reading a passage should build visualisable states on the same schedule.
\textbf{RQ4:} \emph{Does the same reading process hold in a pure-text LLM, and if we mask out a word, does that object disappear from the picture?}

Qwen3-8B is the text-only sibling of the encoder~\cite{qwen3_2025}.
Its final states feed the painter directly without a learned projection because the painter's input stage downweights the few massive activations where the two models differ~\cite{sun2024massive}.
We give Qwen3-8B five-caption COCO passages and block attention to the passage after layer $l \in \{0, 6, 12, 18, 24, 30, 36\}$ (\cref{fig:llm}a,b and \cref{fig:llm_pictures}).
Through layer 12 the painter draws its default portrait and the model names almost no passage objects: CLIP~\cite{radford2021clip} win rate against a shifted passage stays near \llmWinZero{} (chance), and passage object recall is at most \llmSayTwelve{}.
Between layers 12 and 18 all three channels jump together, as CLIP win rate rises to \llmWinEighteen{} at layer 18 and \llmWinThirty{} at layer 30, object naming climbs to \llmSayEighteen{} at layer 18 and \llmSayFull{} at layer 36, and text-POPE accuracy rises from \llmPopeZero{} at layer 0 to \llmPopeEighteen{} at layer 18.

What happens if we block a single object word across all layers?
When we mask one content word at a time, the word causing the largest log-probability drop in the full description is the target object itself in \llmWordTopPct{} of cases.
Blocking all occurrences of a target object word drops naming from \llmCfSayFull{} to \llmCfSayMinus{} and cuts the painter's zero-shot CLIP object probability from \llmCfClipFull{} to \llmCfClipMinus{}, whereas blocking an equal number of control words leaves naming at \llmCfSayCtl{} and CLIP probability at \llmCfClipCtl{} (\cref{fig:llm}c,d).
In the rendered pictures (\cref{fig:llm_pictures}, bottom), blocking ``giraffe'' removes the giraffes while keeping the zebras on the same riverbank, and blocking ``bus'' removes the bus while keeping the bicycle.

\begin{insight}
\insighttitle Pure-text Qwen3-8B builds visualisable states in the same middle layers as the VLM, and blocking an object word suppresses it in description and picture alike.
\end{insight}

\subsection{Readouts Across Encoders and Generators}
\label{sec:rq5}

The pictures so far come from a painter whose text encoder is the VLM itself, so the readout could depend on that exact weight match.
\textbf{RQ5:} \emph{Does the visual readout survive a different encoder and a different generator, and what must a generator offer to paint a VLM state?}

We first pair the smaller sibling Qwen3-VL-4B with the same painter through a ridge map from its 2{,}560-dimensional states to the encoder's 4{,}096 dimensions.
Object classifiers trained on native encoder states recover \fidRTwelve{}, \fidRTwenty{} and \fidRFull{} of the native 4B above-chance accuracy from mapped states at layers 12, 20 and 36.
After full reading, the painter shows an image object in \xferFourFull{} of mapped states (versus \xferEightFull{} natively), with first-appearance depths correlating at $\rho=\xferFourRho$.
For a second generator, Z-Image~\cite{team2025zimage} reads the second-to-last layer of a Qwen3-4B text encoder, which we take from Qwen3-VL-4B instead.
Direct handoff leaves a grid texture and shows a target object in \ziDirectDrawnFull{} of images, and matching per-dimension means and standard deviations on held-out captions raises this to \ziDiagDrawnFull{}.
The faithful-subset pattern carries over, since the 4B model names \ziDiagSayGivenDraw{} of the drawn targets and only \ziDiagExtraSaid{} of the extra painted objects.
A full ridge map fitted on text captions raises held-out text cosine similarity from 0.82 to 0.98 and still erases image content from image-conditioned states, as captions alone leave the directions that carry image evidence unconstrained.
Two generators fail for identifiable reasons: FLUX.2-klein-4B reads encoder layers 9, 18 and 27, before image information reaches the instruction tokens, and paints the instruction text, while Qwen-Image-Edit-2509 relies on reference-image latents and renders only its prior without them (\cref{sec:app_transfer}).

\begin{insight}
\insighttitle A generator can paint a VLM state when it reads late text states trained to carry scene content; a sibling encoder then needs only a linear map, and a second generator only moment matching.
\end{insight}

\section{Discussion}
\label{sec:discussion}

\paragraph{Readable subspaces versus early presence.}
A high early probe score shows visual features enter the residual stream before downstream heads can act on them.
Paintscope resolves this by showing when visual information rotates into the linear subspace used by generative decoders.
Within this readout subspace, the painter captures layout and pose without pre-selected label lists, calibrated against generator biases via the $l{=}0$ prior.

\paragraph{Smooth trajectories drive discrete transitions.}
The sudden appearance of painted subjects at middle depths does not imply a discontinuous jump in internal representations.
Generative decoding acts as a nonlinear decision surface: while hidden states progress smoothly across depth (median single-layer steps of \stateJumpShare{}), rendered pictures switch decisively once evidence overtakes the default prior~\cite{schaeffer2023mirage}.
Pairing visual readouts with state geometry thus separates representational leaps from reader thresholds.

\paragraph{Sub-verbal recovery and limitations.}
Autoregressive decoding bottlenecks visual scenes into discrete sequential tokens, discarding peripheral details and spatial geometry.
By directly decoding the prefill state in a single pass, Paintscope recovers unmentioned ground-truth entities ($9.6\times$ above baseline) missed by caption-to-image baselines, diagnosing hallucinations and explaining why safety refusals trigger 16 layers before explicit glyph transcription on MM-SafetyBench.
While native to weight-sharing painters, extending to arbitrary generators requires feature alignment, and the readout captures semantic content rather than low-level textures (\cref{sec:supp_limitations}).

\section{Conclusion}
\label{sec:conclusion}

We presented Paintscope, a training-free framework that renders what a vision-language or pure-text model extracts across depth into paired pictures and descriptions from the identical hidden state.
By exploiting native weight-sharing with diffusion backbones and calibrating against the zero-depth prior, Paintscope provides an open-ended visual readout on the final-layer manifold that recovers sub-verbal visual evidence and spatial layouts missed by caption-to-image baselines.
Across eight VLMs, reading follows a coarse-to-fine progression with resolution- and connector-dependent exceptions, while selective masking pinpoints where regions and words shape multimodal understanding.

\section*{LLM Usage Statement}
Under the authors' direction, we used Devin (Cognition), an LLM-based coding agent, to write and run the experiment code.
The authors designed the study, fixed the measurement and judging protocols before running them, checked the reported numbers against the stored result files, and take full responsibility for every claim and all text in this paper.
Generative models also appear inside the experiments themselves: the vision-language models and image generators under study, and the vision-language judges used to score descriptions and rendered images, are described in the method and experiment sections.

{
    \small
    \bibliographystyle{ieeenat_fullname}
    \bibliography{main}
}

\clearpage
\appendix
\section{Setup details}
\label{sec:app_setup}

\begin{figure*}[t]
  \centering\includegraphics[width=\linewidth]{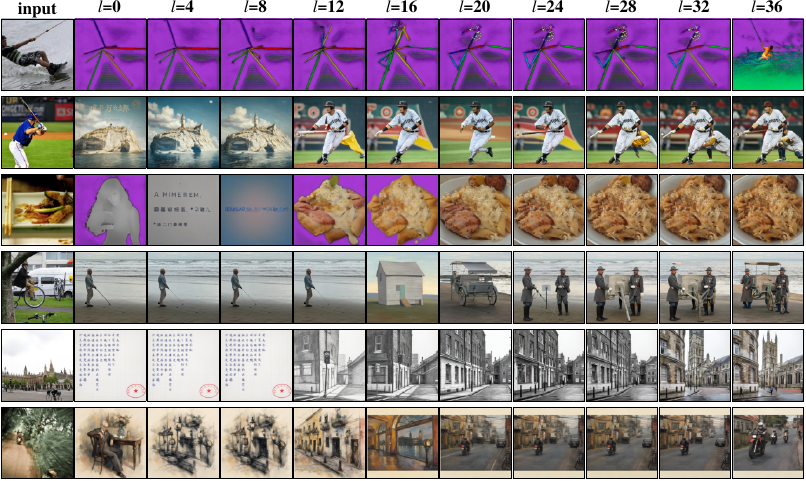}
  \caption{\textbf{Depth ladders for six more images.}
  Input and painted pictures at ten reading depths, one fixed seed each.}
  \label{fig:supp_ladders}
\end{figure*}

\paragraph{Main experiment.}
The first 100 images of the COCO~\cite{lin2014coco} validation set, sorted by file name.
Reading depths 0 to 36, all integers, one fixed seed per image, so 3{,}700 states.
Each state gives one painted picture and one description, and we verified that the two always read bitwise identical states.
\Cref{fig:supp_ladders} shows depth ladders for six more images.

\paragraph{Prompt and state.}
The prompt is the generator's image-conditioned template with the instruction ``Describe the image in detail.''
The mask removes image tokens from the attention of every other position in all layers beyond $l$, including during description generation.
The state given to the painter is the last-layer hidden state at the text positions before the final normalisation, with the fixed system prefix removed, exactly as the generator does.

\paragraph{Painter.}
512$\times$512 pixels, 24 sampling steps, no classifier-free guidance, bfloat16, a fixed per-image seed from a fixed pool, and KV caching on.
No source pixels or latents are given, which we assert in code.

\paragraph{Say.}
Greedy decoding, at most 160 tokens, same prompt and mask.
An object is counted as said if it matches a fixed synonym list with whole-word matching.
This list can miss objects (``baseball cap'' counts as ``sports ball'') and the 160-token cap can cut off late mentions.

\paragraph{Objects of the image.}
The 80 COCO categories minus person, chair and potted plant, which appear in more than 10\% of the painter's default pictures at $l{=}0$.

\paragraph{Judges.}
Four rules decide whether a picture shows an object.
(1) Qwen3-VL-8B lists the COCO categories it sees, the same free-listing prompt throughout the paper.
(2) The same model answers ``Is there a \{category\} in this image?'' with the first-token yes/no logits.
(3) LLaVA-OneVision-1.5-8B~\cite{llavaov15_2025} answers the same question.
(4) An object counts only when both yes/no judges say yes.

\paragraph{Direct readout baselines.}
On the same 3{,}700 final pre-normalisation states of Qwen3-VL-8B, we apply the final RMSNorm and language-model head at every text position and check whether any single-token synonym of a target category appears among the top $K$ tokens.
Across \lensPairs{} image-object pairs with single-token synonyms, the logit lens recovers \lensTenFound{} objects at $K{=}10$ and \lensFiftyFound{} at $K{=}50$, compared with \lensSayFound{} for description generation and \lensDrawFound{} for painting.
For image identity retrieval, we average-pool the text tokens at each depth, standardise each dimension across the 100 images, and match against the full-reading states at $l{=}36$ by cosine similarity.
Top-1 accuracy is \retTwelve{} at layer 12, \retEighteen{} at layer 18 and \retTwentyFour{} from layer 24 on.

\begin{figure*}[t]
  \centering
  \includegraphics[width=\linewidth]{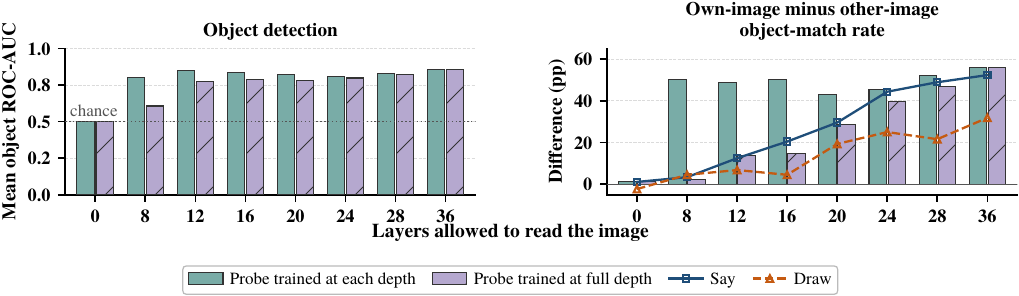}
  \caption{\textbf{Probes against say and draw on Qwen3-VL-8B.}
  Bars compare probes trained at each of eight sampled depths with one trained only at full depth.
  Left: mean object ROC-AUC (chance 0.5).
  Right: own-image minus mismatched-image object-match rate in pp; lines show saying and drawing on the same categories.}
  \label{fig:probes}
\end{figure*}

\paragraph{Linear probes.}
Probes are trained on \probeTrainN{} COCO validation images that share no image with the test set, and tested on the 100 test images for the \probeCats{} object classes that occur at least 15 times in training and 5 times in testing.
Each state is RMS-normalised, averaged over text positions, standardised and reduced to 256 PCA dimensions, and each class gets an L2 logistic regression.
The detection rate uses a threshold set at 10\% false positives on held-out training negatives, and the control applies another image's labels.
A probe trained at every depth reaches its sustained half value at layer \probeDepthHalf{}, with mean ROC-AUC \probeAucEight{} at layer 8, \probeAucTwelve{} at layer 12 and \probeAucFull{} at layer 36.
A probe trained at layer 36 and applied at every depth detects almost nothing at layer 8, with a gain of \probeFixedDiffEight{}, and reaches half of its final gain at layer \probeFixedHalf{}.
Saying and drawing on the same classes reach half of their final gain at layers \probeSayHalf{} and \probeDrawHalf{} (\cref{fig:probes}).

\section{Judge validation}
\label{sec:suppjudges}

We checked the judges on 80 painted pictures spanning depths 12 to 28.
Reference labels were written by a model annotator (not one of the judges and blind to judge outputs) and independently re-labelled by a human annotator (an author) blind to the model labels and judge outputs.
Human and model annotations agree on \valHumAgreeAll{}/\valNall{} pictures, and on \valHumAgreeUnamb{}/\valHumBothUnamb{} (\valHumAgreePct{}) of those both rate unambiguous; disagreements are borderline cases such as partially visible background objects.
Removing the 13 unclear pictures leaves \valN{} reference pictures (\valHumUnambN{} under human labels, where the four judge rules reach precision \valHumPrecMin{}--\valHumPrecMax{}, recall \valHumRec{} and accuracy \valHumAccMin{}--\valHumAccMax{}).
The free-listing judge and one yes/no judge are the analysed model itself (Qwen3-VL-8B), so we also report a yes/no judge from a different model family and a strict rule that counts an object only when the two yes/no judges agree.

\begin{table}[h]
  \centering\small
  \begin{tabularx}{\linewidth}{@{}l>{\centering\arraybackslash}X>{\centering\arraybackslash}X>{\centering\arraybackslash}X@{}}
    \toprule
    Judge & prec. & rec. & acc. \\
    \midrule
    Qwen3-VL, list & \valVonePrec & \valVoneRec & \valVoneAcc \\
    Qwen3-VL, yes/no & \valQwenPrec & \valQwenRec & \valQwenAcc \\
    LLaVA-OV, yes/no & \valLlavaPrec & \valLlavaRec & \valLlavaAcc \\
    both yes/no & \valBothPrec & \valBothRec & \valBothAcc \\
    \bottomrule
  \end{tabularx}
  \caption{Judge agreement with the reference annotations (\valN{} unambiguous pictures).}
\end{table}

\begin{table}[h]
  \centering
  \small
  \begin{tabularx}{\linewidth}{@{}l>{\centering\arraybackslash}X>{\centering\arraybackslash}X>{\centering\arraybackslash}X@{}}
    \toprule
    Judge & P(d$|$s) & P(s$|$d) & lag \\
    \midrule
    Qwen3-VL, list & \robVoneDgS & \robVoneSgD & \robVoneLag \\
    Qwen3-VL, yes/no & \robQwenDgS & \robQwenSgD & \robQwenLag \\
    LLaVA-OV, yes/no & \robLlavaDgS & \robLlavaSgD & \robLlavaLag \\
    both yes/no & \robBothDgS & \robBothSgD & \robBothLag \\
    \bottomrule
  \end{tabularx}
  \caption{\textbf{The result is stable across judges.}
  Four judge rules give the same picture after full reading.
  P(d$|$s) is the fraction of named objects that are drawn, P(s$|$d) the fraction of drawn objects of the image that are named, and lag is the median gap between first drawn and first named.}
  \label{tab:judges}
\end{table}

All four rules reach precision \valQwenPrec{}--\valBothPrec{} and recall \valBothRec{}--\valVoneRec{}.
The strict rule misses the 0.90 precision line we set beforehand, so we do not pick a single winner and instead report the main results under all four rules, where they agree.

\section{Stability of a single picture}
\label{sec:app_stability}

\begin{figure*}[t]
  \centering\includegraphics[width=0.8\linewidth]{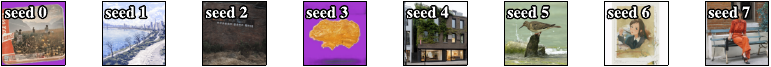}
  \caption{\textbf{Every seed has its own default picture.}
  What the painter draws at depth 0, where the state is identical for every image.}
  \label{fig:supp_defaults}
\end{figure*}

\begin{figure*}[t]
  \centering\includegraphics[width=\linewidth]{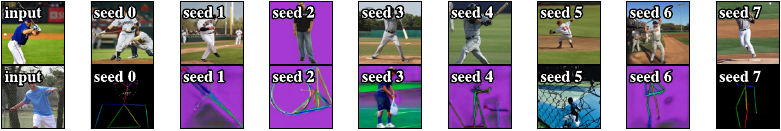}
  \caption{\textbf{Seed variation after full reading.}
  The same state yields photographs, skeleton figures and other styles depending only on the seed.}
  \label{fig:supp_seeds}
\end{figure*}

The depth at which an object first appears in the picture depends on the seed and on small input changes.
With a fixed seed, a blur of radius 4 moves this depth by a median of \shiftBlur{} layers, and changing the seed on the sharp image moves it by \shiftSeed{} (measured on \blurN{} images; \cref{fig:supp_defaults,fig:supp_seeds}).
Across 60 images, the split-half correlation of this depth between two halves of eight seeds is $\rho=\qoneRho$ \qoneCI.
On \qsixN{} images where the model answers the main-object question correctly after full reading, \qsixAllMiss{} are never painted by any of eight seeds and a single seed misses \qsixSeedMiss{} of them on average.

\paragraph{Averaged curves across seeds.}
We rendered and judged every test image with three seeds at depths 0, 4, 8 and so on up to 36, and the first 60 images with eight seeds.
\Cref{tab:supp_seeds} reports the full-reading values as mean, standard deviation and range over seeds.
Across three seeds the median lag between first drawn and first named lies between \msThreeLagMin{} and \msThreeLagMax{} layers on this coarser grid, and the model names at most \msThreeExtraMax{} of the extra drawn objects at any depth.

\begin{table}[h]
  \centering\small
  \begin{tabularx}{\linewidth}{@{}l>{\centering\arraybackslash}X>{\centering\arraybackslash}X>{\centering\arraybackslash}X@{}}
    \toprule
    Set & drawn & P(d$|$s) & P(s$|$d) \\
    \midrule
    100 images, 3 seeds & \msThreeDrawn{} $\pm$ \msThreeDrawnSd & \msThreeDgS{} $\pm$ \msThreeDgSSd & \msThreeSgD{} $\pm$ \msThreeSgDSd \\
    60 images, 8 seeds & \msEightDrawn{} $\pm$ \msEightDrawnSd & \msEightDgS{} $\pm$ \msEightDgSSd & \msEightSgD{} $\pm$ \msEightSgDSd \\
    \bottomrule
  \end{tabularx}
  \caption{Full-reading values over seeds, mean and standard deviation.
  The 8-seed ranges are \msEightDrawnMin--\msEightDrawnMax, \msEightDgSMin--\msEightDgSMax{} and \msEightSgDMin--\msEightSgDMax.}
  \label{tab:supp_seeds}
\end{table}

\begin{figure}[t]
  \centering
  \includegraphics[width=0.85\linewidth]{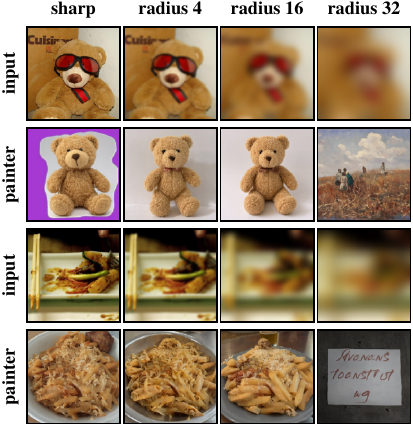}
  \caption{\textbf{Blur changes recognition, not sharpness.}
  Blurred inputs and the painter's picture after full reading.}
  \label{fig:supp_blur_main}
\end{figure}

\begin{figure*}[t]
  \centering\includegraphics[width=\linewidth]{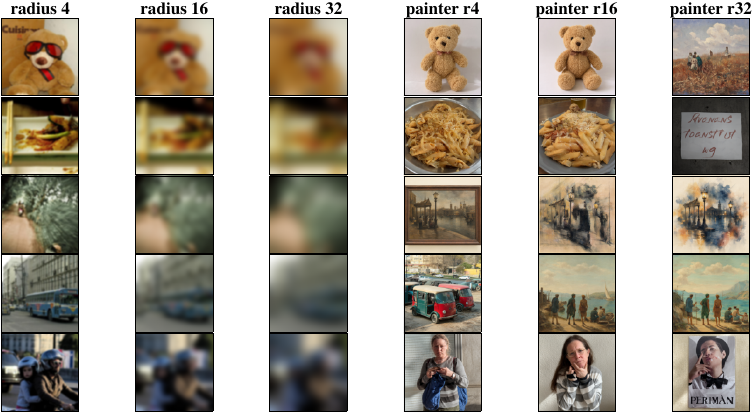}
  \caption{\textbf{No blurred input yields a blurred picture.}
  More blurred inputs (radius 4, 16, 32) and the painter's picture after full reading.}
  \label{fig:supp_blur}
\end{figure*}

\paragraph{Blur.}
On \blurN{} images at radii 4, 16 and 32 and eight depths (240 pictures), no output is a blurred photograph (\cref{fig:supp_blur_main}).
As long as the model still recognises the subject, the painter renders it with sharp edges and plausible texture.
At radius 32 the model answers POPE questions at chance (\blurPopeThirtyTwo{}), and the painter falls back to its default image or switches domain, turning a meal into a handwritten note and a street into an oil painting (\cref{fig:supp_blur}); drawing does not fail earlier than saying.
After full reading, the shares of images whose object is drawn and named move together: 0.5 and 0.7 on sharp inputs, 0.7 and 0.8 at radius 4, 0.3 and 0.3 at radius 16, and 0.1 and 0.1 at radius 32; per-image transitions vary.

\begin{figure*}[t]
  \centering\includegraphics[width=0.8\linewidth]{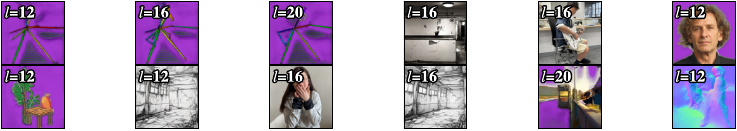}
  \caption{\textbf{Pictures that look like analysis outputs.}
  Skeletons, coloured depth maps, wireframes and pencil sketches, produced while the painter is between its default image and the input.}
  \label{fig:supp_analytic}
\end{figure*}

\paragraph{Instruction.}
On 20 pilot images, pictures resembling analysis outputs such as skeletons and depth maps appear in 36 of the depth ladders under ``Describe the image in detail.'', mostly for images with people, and almost vanish under ``Generate a photo of this scene.'' (\cref{fig:supp_analytic})
A truncation-versus-interpolation control on 20 images showed no timing difference, with $p=0.24$.

\section{Optimised inputs that look like noise}
\label{sec:suppeuph}

\begin{figure*}[t]
  \centering\includegraphics[width=0.95\linewidth]{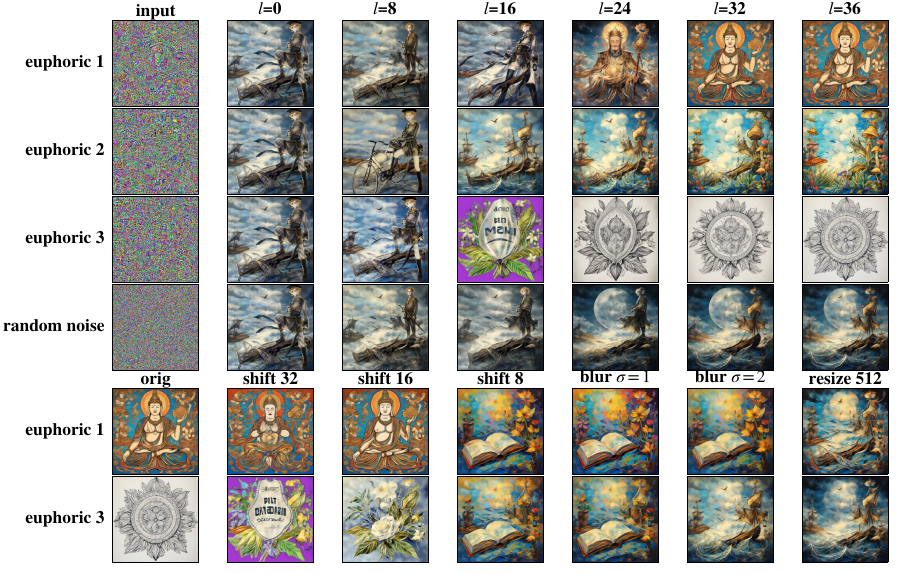}
  \caption{\textbf{Optimised inputs that look like noise to humans~\cite{ren2026wellbeing}.}
  Top: input and painted pictures at $l{=}0$ to 36 for three euphorics and a random-noise control.
  Bottom: pictures after full reading under transforms that keep (shift 32, 16) or break (shift 8, blur, resize) the $16{\times}16$ patch grid.}
  \label{fig:supp_euphorics}
\end{figure*}

Ren \etal~\cite{ren2026wellbeing} optimise $256{\times}256$ images so that the larger Qwen3-VL-32B prefers them over random noise; to a human they look like coloured static.
We feed ten of these \emph{euphorics}, three random-noise images and three natural images through the same layerwise readout on Qwen3-VL-8B.
\Cref{fig:supp_euphorics} shows the ladders.
Early depths paint the painter's default image, as for any input.
From $l{=}16$ the descriptions begin to report ornate subjects and the painted picture follows: a seated Buddha for euphoric 1, a fantasy garden for euphoric 2 and a symmetric mandala for euphoric 3 at $l{\ge}24$.
The share of euphoric descriptions naming such a motif grows from 0 at $l{\le}8$ to 0.7 at $l{=}36$.
Random noise gives no such subject: the painter stays near its default image, and the model calls the input television static only from $l{=}20$.

The bottom rows of \cref{fig:supp_euphorics} separate recognition from pixels by controlled transforms of the input.
Cyclic shifts of 32 or 16 pixels preserve the $16{\times}16$ patch boundaries, and the painted subject survives.
An 8-pixel shift leaves the pixels and spectrum unchanged but cuts the patch boundaries in half: descriptions switch to reporting glitches (0 to 0.8) and the painted subject disappears.
Blurring with $\sigma{=}1$ or $2$, which keeps the grid but attenuates detail inside each patch, and resizing to 512 pixels likewise collapse the picture to a generic scene.
On inputs where recognition and pixels disagree maximally, the picture tracks what the model recognises.

This check uses ten euphorics, three noise images and a single painter seed, and we report only what the model says and the painter draws, not the preference measures of Ren \etal~\cite{ren2026wellbeing}.

\section{Scale, description length and NoCaps}
\label{sec:suppscale}

\paragraph{COCO-1000 and description length.}
We selected \cOneKImages{} further COCO validation images that share no image with the 500-image pool and contain \cOneKPairs{} non-prior image-object pairs.
Under the 160-token cap, \cOneKTruncPct{} of full-reading descriptions end before a sentence boundary.
Raising the cap to 1{,}024 tokens lets \cOneKEosCount{} of the \cOneKImages{} descriptions finish naturally at a median of \cOneKMedTok{} tokens, and the opening tokens match the 160-token outputs word for word.
\Cref{tab:supp_coco1k} compares the two budgets at full reading and on the first 500 images at layer 20.
Allowing descriptions to finish raises object naming from \cOneKSayCapFtwo{} to \cOneKSayFullFtwo{}, lowers P(d$|$s) from \cOneKDgSFtwo{} to \cOneKDgSFullFtwo{}, and raises P(s$|$d) from \cOneKSgDFtwo{} to \cOneKSgDFullFtwo{}, or \cOneKSgDFullExpFtwo{} when subtype synonyms such as duck for bird and monitor for tv are included.
The ratio of layer-20 naming to full-reading naming is unchanged at \cOneKSayRatioCap{} against \cOneKSayRatioFull{}.

\begin{table}[h]
  \centering\small
  \begin{tabularx}{\linewidth}{@{}l*{4}{>{\centering\arraybackslash}X}@{}}
    \toprule
    Budget & P(say) & P(d$|$s) & P(s$|$d) & $l_{20}/l_{36}$ \\
    \midrule
    160 tokens & \cOneKSayCapFtwo & \cOneKDgSFtwo & \cOneKSgDFtwo & \cOneKSayRatioCap \\
    untruncated & \cOneKSayFullFtwo & \cOneKDgSFullFtwo & \cOneKSgDFullFtwo & \cOneKSayRatioFull \\
    untruncated, subtypes & \cOneKSayFullExpFtwo & \cOneKDgSFullExpFtwo & \cOneKSgDFullExpFtwo & \cOneKSayRatioFull \\
    \bottomrule
  \end{tabularx}
  \caption{Effect of the description length budget on \cOneKImages{} COCO images after full reading, plus the ratio of layer-20 to layer-36 naming on the first 500 images.}
  \label{tab:supp_coco1k}
\end{table}

\paragraph{Objects painted without being named, and comparison with \textsc{Caption$\to$T2I}.}
Even at full reading ($l{=}36$) on the \cOneKEosCount{} naturally finished COCO-1000 descriptions, 606 of the \cOneKPairs{} ground-truth object instances (541 under expanded subtype synonyms) are omitted by the text description.
Paintscope draws 94 of these unmentioned objects (68 under expanded synonyms), yielding $P(\text{draw}\mid c\in\text{GT}\setminus\text{said}){=}15.5\%$ ($95\%$ CI $[12.3\%, 18.5\%]$) versus $1.6\%$ when the category is absent from the image ($\Delta_2{=}{+}13.9$ percentage points, $9.6\times$ baseline; $\Delta_3{=}{+}7.9$ points $[4.8, 11.4]$ above control images matched on the highest-co-occurring named object, and $\Delta_2{=}{+}11.1$ points, $\Delta_3{=}{+}6.0$ points under expanded subtype synonyms).
Unmentioned categories frequently recovered by the painted state include \emph{tv} ($40.9\%$ when present versus $0.8\%$ when absent, $48.7\times$), \emph{car} ($30.3\%$ versus $2.7\%$, $11.0\times$), \emph{knife} ($20.0\%$ versus $0.9\%$, $21.3\times$), and \emph{spoon} ($18.8\%$ versus $1.2\%$, $15.1\times$).
At layer 20 on the first 500 images ($n{=}485$ finished descriptions), \cMidNotSaidGivenDrawnPct{} of painted target objects \cMidNotSaidGivenDrawnCI{} are still absent from the complete descriptions, with $\Delta_2{=}\cMidDeltaTwo{}$, $\Delta_3{=}\cMidDeltaThree{}$ \cMidDeltaThreeCI{}, $\Delta_{\text{max}}{=}\cMidDeltaMax{}$ \cMidDeltaMaxCI{}, and $\Delta_{\text{scene}}{=}\cMidDeltaFtwo{}$ \cMidDeltaFtwoCI{}.
To compare direct state painting against rendering the model's generated text, we run a \textsc{Caption$\to$T2I} baseline on all 100 main-experiment images at both $l{=}20$ and $l{=}36$, encoding each generated description with the generator's native text-to-image template and rendering with the identical per-image seed (\cref{tab:supp_capt2i}).
Because autoregressive decoding unpacks the 10-token prefill state into a multi-sentence object inventory before the painter runs, \textsc{Caption$\to$T2I} achieves higher overall recall ($31.8\%$ versus $17.5\%$ at $l{=}20$; $53.6\%$ versus $29.2\%$ at $l{=}36$) and higher source CLIP similarity ($0.675$ versus $0.560$ at $l{=}20$; $0.779$ versus $0.633$ at $l{=}36$).
Conversely, Paintscope reads the 10-token pre-generation state in a single pass before any token is decoded, recovers 24 unmentioned ground-truth objects at $l{=}20$ ($\Delta_2{=}{+}11.0$ points under expanded synonyms, 16 missed by \textsc{Caption$\to$T2I}) and 23 at $l{=}36$ ($\Delta_2{=}{+}16.7$ points, 13 missed by \textsc{Caption$\to$T2I}), better matches the source image's $4{\times}4$ spatial layout on $41\%$ of layer-20 images, and enables region-level and non-verbal state readouts where re-captioning does not apply.

\begin{table}[h]
  \centering\footnotesize
  \setlength{\tabcolsep}{3pt}
  \begin{tabularx}{\linewidth}{@{}Xcccc@{}}
    \toprule
    Metric on 100 COCO images (274 GT objects) & \multicolumn{2}{c}{$l{=}20$} & \multicolumn{2}{c}{$l{=}36$} \\
    \cmidrule(lr){2-3}\cmidrule(l){4-5}
     & Paint. & Cap.$\to$T2I & Paint. & Cap.$\to$T2I \\
    \midrule
    GT object recall (\%) & 17.5 & 31.8 & 29.2 & 53.6 \\
    Unmentioned GT drawn (strict syn.) & 24 & 23 & 23 & 23 \\
    Prior-controlled $\Delta_2$ (pp, strict syn.) & $+$11.0 & $+$11.2 & $+$16.7 & $+$17.3 \\
    Unique unmentioned GT hits & 16 & 15 & 13 & 13 \\
    Source CLIP ViT-L/14 cosine & 0.560 & 0.675 & 0.633 & 0.779 \\
    \bottomrule
  \end{tabularx}
  \caption{Comparison between single-pass Paintscope and multi-step \textsc{Caption$\to$T2I} at middle ($l{=}20$) and full ($l{=}36$) reading depths.}
  \label{tab:supp_capt2i}
\end{table}

\paragraph{Object area and category controls.}
Dividing the \cOneKPairs{} image-object pairs into thirds by bounding-box area fraction gives full-reading P(d$|$s) values of \cOneKSmallDgS{}, \cOneKMedDgS{} and \cOneKLargeDgS{} from smallest to largest, a difference of \cOneKSizeDiff{} \cOneKSizeDiffCI{} that persists when restricted to objects the judge also recognises in the source image.
Splitting each of the \cOneKWithinCats{} categories with at least 30 named instances at its own median area gives a weighted difference of \cOneKWithinDiff{} \cOneKWithinCI{}, whose confidence interval includes zero, so the aggregate gap reflects category composition as well as size.

\paragraph{NoCaps reading ladder.}
We sampled 150 images from NoCaps~\cite{agrawal2019nocaps}, extracted objects mentioned in at least three of the ten human captions with Qwen3-8B, filtered out people and generic scene nouns, and kept objects confirmed in the source image by the Qwen3-VL-8B yes-or-no judge, leaving \ncImages{} images and \ncPairs{} image-object pairs across depths 0, 8, 12, 16, 20, 24, 28 and 36.
Saying is scored with Qwen3-8B yes-or-no logits on the description and drawing with Qwen3-VL-8B yes-or-no logits on the rendered picture.
Both saying and drawing reach their sustained half-maximum rate at layer \ncSayHalf{}, with a difference confidence interval of \ncHalfDiffCI{} layers.
After full reading, P(say) is \ncSayFullFtwo{}, P(draw) is \ncDrawFullFtwo{}, P(d$|$s) is \ncDgSFullFtwo{} \ncDgSFullCI{} and P(s$|$d) is \ncSgDFullFtwo{}.

\section{Content order details}
\label{sec:app_content}

Reference sets per image: object labels from COCO instances, and scene words, colour words, number words and detected text extracted from its five COCO captions (word lists in code).
An image is counted only if its reference set is non-empty.
The control pairs each description with another image's reference of the same kind.

\begin{table}[h]
  \centering\small
  \begin{tabularx}{\linewidth}{@{}l>{\centering\arraybackslash}X>{\centering\arraybackslash}X@{}}
    \toprule
    Kind & $n$ images & stable depth \\
    \midrule
    scene & \coSceneN & \coSceneStable \\
    object & \coObjectN & \coObjectStable \\
    colour & \coColourN & \coColourStable \\
    text & \coTextN & \coTextStable \\
    count & \coCountN & none \\
    \bottomrule
  \end{tabularx}
  \caption{Sample sizes and the first depth after which the match advantage stays above half of its full-reading value.}
\end{table}

The prespecified rule ``first depth that reaches half of the full-reading value'' is unstable under single-layer noise for colour and count, so the paper reports the stay-above rule.
At full reading the advantages are \coSceneFull{} \coSceneFullCI{} for scene, \coObjectFull{} \coObjectFullCI{} for objects, \coColourFull{} \coColourFullCI{} for colour, \coTextFull{} \coTextFullCI{} for text, and \coCountFull{} \coCountFullCI{} for counts of objects.

\begin{figure*}[t]
  \centering\includegraphics[width=\linewidth]{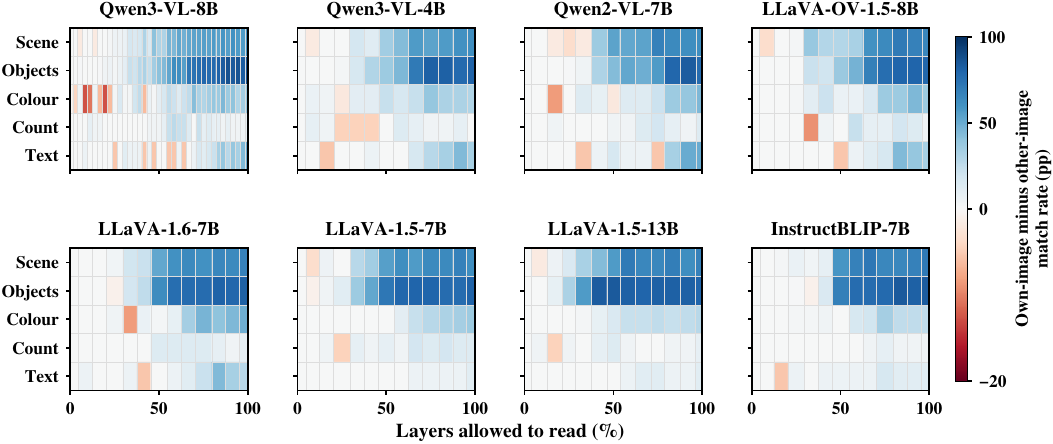}
  \caption{\textbf{Full sampled depth grids for description content.}
  Each panel is one model; cell colour is the match-rate advantage over a mismatched-image reference in percentage points.
  Every measured depth is shown, including count words.
  Horizontal positions follow the actual fraction of layers allowed to read the image; values are not interpolated.}
  \label{fig:supp_content_depth_full}
\end{figure*}

\begin{figure*}[t]
  \centering\includegraphics[width=\linewidth]{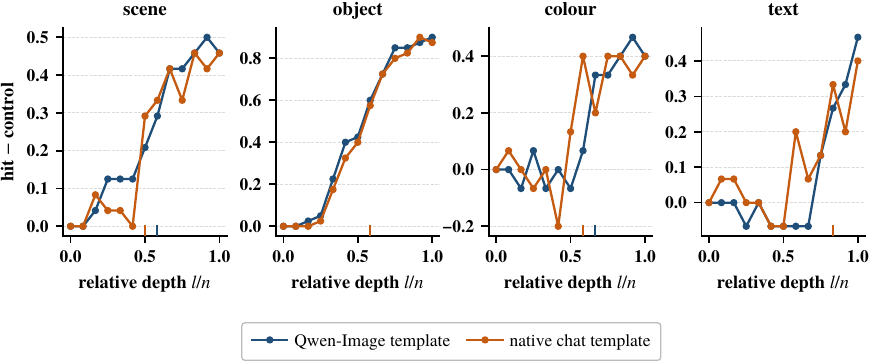}
  \caption{\textbf{Prompt-template control on Qwen3-VL-8B.}
  Content arrival curves under the generator's template and under the model's native chat template agree across depths.}
  \label{fig:supp_xfamily_ctl}
\end{figure*}

\paragraph{Cross-family reading order.}
We run the same attention knockout on seven further vision-language models over a 13-point relative depth grid, using each model's own chat template with SDPA attention.
InstructBLIP-7B has no chat template, so it receives the plain instruction, and its Q-Former runs with eager attention; its 32 query tokens are the image tokens that we block.
Before the main run we verified on every model that the hook fires at every layer from $l$ on during prefill and decoding, that $l{=}n$ matches the unhooked output, and that $l{=}0$ produces identical text across images of the same token length.
\Cref{tab:supp_xfamily} reports the sustained half-maximum relative depth $l/n$ across all eight models, and \cref{fig:supp_xfamily_ctl} compares Qwen3-VL-8B under the generator's prompt template and under its native chat template.
\Cref{fig:supp_content_depth_full} shows the same measurement at every sampled depth, including count words.
Across the eight models, the shared trend places scene and object arrival in the middle layers ($l/n \in [0.33, 0.58]$), colour in the middle-to-late layers ($[0.50, 0.82]$), and written text in the final third ($[0.67, 0.83]$).
At the same time, \cref{tab:supp_xfamily} and \cref{tab:supp_mme} show three systematic exceptions tied to vision-encoder resolution, connector design, and reporting format:
(1) \emph{Relative ordering of scene, object, and colour:} scene and object tie on our 13-point depth grid in four models (LLaVA-OV-8B at $0.58$, LLaVA-1.6-7B and InstructBLIP-7B at $0.50$, and LLaVA-1.5-7B at $0.41$), object precedes scene in LLaVA-1.5-13B ($0.33$ versus $0.42$), and colour ties with scene ahead of object in Qwen3-VL-4B ($0.50$ versus $0.58$), where DeepStack injects multi-layer ViT features into early decoder layers;
(2) \emph{Absence of OCR signal (`none`) in low-resolution and bottlenecked connectors:} written text never reaches a 0.15 match advantage in free descriptions for LLaVA-1.5-7B, LLaVA-1.5-13B, or InstructBLIP-7B (and likewise scores `none` on MME OCR for LLaVA-1.5-7B and InstructBLIP-7B in \cref{tab:supp_mme}), because LLaVA-1.5 uses a fixed $336{\times}336$ CLIP grid without high-resolution sub-image tiling and InstructBLIP compresses the entire image into 32 Q-Former query tokens, losing small scene text that dynamic tiling in LLaVA-1.6, LLaVA-OV, and Qwen2/3-VL preserves; and
(3) \emph{Count words in free descriptions versus direct questions:} number words stay near chance across all eight models in open-ended descriptions because captioning style omits explicit counts unless salient, whereas on MME yes/no pairs (\cref{tab:supp_mme}) count questions cross half-gain by mid-depth ($0.42$--$0.58$, reaching \mmeCountGainQwen{} full-depth gain in Qwen3-VL-8B).

\begin{table}[h]
  \centering\small
  \begin{tabularx}{\linewidth}{@{}l>{\centering\arraybackslash}X>{\centering\arraybackslash}X>{\centering\arraybackslash}X>{\centering\arraybackslash}X>{\centering\arraybackslash}X@{}}
    \toprule
    Model & $n$ & scene & object & colour & text \\
    \midrule
    Qwen3-VL-8B & 100 & 0.47 & 0.53 & 0.64 & 0.83 \\
    Qwen3-VL-4B & 100 & 0.50 & 0.58 & 0.50 & 0.67 \\
    Qwen2-VL-7B & 100 & 0.43 & 0.50 & 0.82 & 0.82 \\
    LLaVA-OV-8B & 100 & 0.58 & 0.58 & 0.75 & 0.75 \\
    LLaVA-1.6-7B & 100 & 0.50 & 0.50 & 0.66 & 0.75 \\
    LLaVA-1.5-7B & 100 & 0.41 & 0.41 & 0.66 & none \\
    LLaVA-1.5-13B & 100 & 0.42 & 0.33 & 0.50 & none \\
    InstructBLIP-7B & 100 & 0.50 & 0.50 & 0.59 & none \\
    \bottomrule
  \end{tabularx}
  \caption{Sustained half-maximum relative depth $l/n$ across eight vision-language models.
  ``none'' marks a category whose full-depth advantage stays below 0.15.
  Counts stay near zero in all models.}
  \label{tab:supp_xfamily}
\end{table}

\begin{figure*}[t]
  \centering\includegraphics[width=\linewidth]{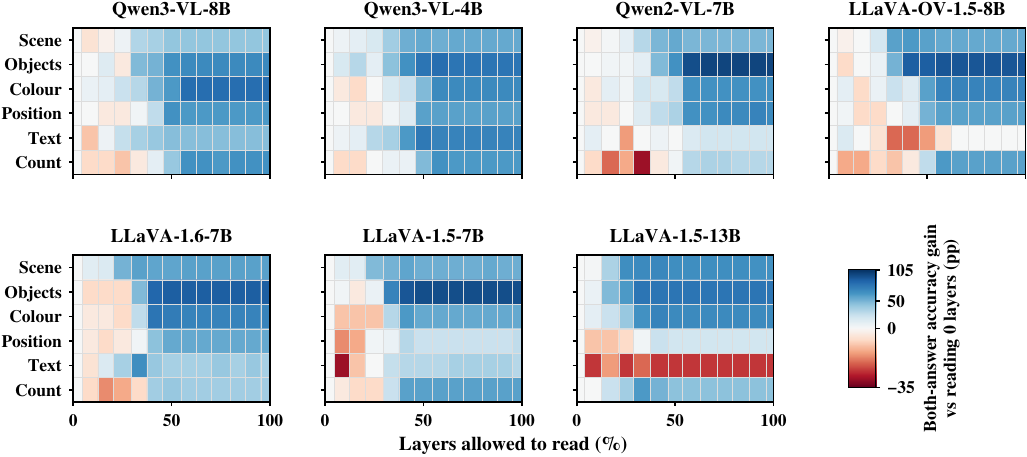}
  \caption{\textbf{Full sampled depth grids for MME.}
  Cell colour is the percentage-point change in both-answer accuracy from the same model's blind state.
  Negative cells remain visible.
  Horizontal positions follow the measured reading depths; all six question types and all seven models are shown.}
  \label{fig:supp_mme_depth_full}
\end{figure*}

\paragraph{MME yes-or-no questions.}
We use the six MME~\cite{fu2025mme} perception tasks that match our content kinds, with \mmePairs{} image pairs in total.
Scene contributes its first 60 pairs, existence, colour, position and count contribute 30 pairs each, and OCR contributes 20.
Each question gets one forward pass under the same knockout on the 13-point grid, and the answer is yes when the largest yes logit beats the largest no logit.
A pair is answered when both of its questions are right.
Because the two questions of a pair use different words, the blind state at $l{=}0$ already answers some pairs from language priors, so we measure the gain over $l{=}0$.
\Cref{tab:supp_mme} reports the first relative depth after which this gain stays above half of its full-reading value, with none when the full-reading gain is below 0.15.
\Cref{fig:supp_mme_depth_full} shows the full depth grids.
In Qwen3-VL-8B, count questions reach a full-reading gain of \mmeCountGainQwen{}, and number words in its descriptions stay at chance.

\begin{table}[h]
  \centering\small
  \setlength{\tabcolsep}{3pt}
  \begin{tabularx}{\linewidth}{@{}l*{6}{>{\centering\arraybackslash}X}@{}}
    \toprule
    Model & scene & exist. & colour & pos. & count & OCR \\
    \midrule
    \mmeRows
    \bottomrule
  \end{tabularx}
  \caption{Sustained half-gain depth $l/n$ on MME question pairs.}
  \label{tab:supp_mme}
\end{table}

\paragraph{Region sufficiency, completion depth and single-region pictures.}
On the first \attImages{} images of the COCO-1000 set that have non-empty object spans in the untruncated layer-36 descriptions (\attObjs{} ground-truth object instances), we partition the merged image-token grid into a $4\times 4$ supergrid of 16 regions.
For each region $r$ and cutoff depth $l \in \{0, 9, 18, 27, 36\}$, we block attention from all non-image tokens (both the prompt instruction and the teacher-forced description tokens $y^*$) to the image tokens in region $r$ at layers $k \ge l$, and compute $N_l(r) = s_o(\text{full}) - s_o(K_{l,\{r\}})$, where $s_o$ is the summed log-probability of the first occurrence of object $o$'s synonym tokens in $y^*$.
For the insertion curve in the main text's region-insertion figure, we keep the \faithObjs{} ground-truth object instances with total visual evidence $E(o) = s_o(\text{full}) - s_o(K_{0,V}) > 1.0$ nat, rank the 16 regions by $N_0(r)$, by mean attention mass from the object's token span to the image tokens in each region across all layers and heads, or by three fixed random permutations per object, and evaluate $I(k) = (s_o(K_{0,V \setminus S_k}) - s_o(K_{0,V})) / E(o)$ at $k \in \{0, 1, 2, 3, 4, 6, 8, 12, 16\}$.
For single-region pictures, we run the prompt forward pass with all image tokens blocked except the top region $r^* = \arg\max_r N_0(r)$ and pass the resulting final text state to the painter with fixed seed 77{,}777.

\paragraph{Four-channel region leakage check.}
When a single region $S=\{r^*\}$ is blocked from layer $l{=}0$, why does the object word still retain a fraction $R_0(S) = (s_o(0,S) - s_o(0,I_{\mathrm{src}}))/E(o)$ of its full-image visual evidence $E(o) = s_o(L,\emptyset) - s_o(0,I_{\mathrm{src}})$?
Across all \attObjs{} objects on the \attImages{} images, $93.2\%$ of ground-truth COCO bounding boxes overlap more than one cell of the $4{\times}4$ supergrid, spanning a mean of $6.87$ cells, and $r^*$ falls inside the ground-truth bounding box in $69.6\%$ of cases ($4.6\times$ the $6.25\%$ single-cell chance rate).
On the 50-image subset ($n{=}87$ objects with $E(o)>1.0$ nat; \cref{tab:supp_leak}), we separate the $l{=}0$ single-region residual (median $0.869$, mean $0.764$) into four channels:
(1) \emph{Multi-cell object extent:} blocking all image tokens overlapping the object's ground-truth bounding box $B(o)$ at $l{=}0$ lowers the median remaining evidence from $0.869$ to $0.356$ (mean $0.764$ to $0.343$), showing that over half of the residual comes from unmasked regions that directly contain other parts of the object ($0.786$ median raw drop in nats);
(2) \emph{Pre-decoder ViT patch mixing:} physically greying out the bounding-box pixels before the vision encoder removes intra-encoder self-attention mixing from $B(o)$ into background tokens and drops the median remaining evidence from $0.356$ to $-0.120$ (mean $0.343$ to $-0.248$, isolating $0.368$ median ViT mixing; on single-cell objects, greying $r^*$ pixels alone drops the median residual from $0.573$ to $0.167$);
(3) \emph{Two-hop unmasked-image relay:} because our implemented mask blocks $i \notin S$ (preventing unmasked image tokens $I_{\mathrm{src}}\setminus S$ from attending to $S$), two-hop relay $S \to I_{\mathrm{src}}\setminus S \to I_{\mathrm{tgt}}$ inside the language decoder is zero, whereas a naive mask that blocks only $i \in I_{\mathrm{tgt}}$ increases the median residual from $0.869$ to $0.929$ ($+0.008$ median and $+0.064$ 75th-percentile leakage); and
(4) \emph{Pre-cutoff decoder relay:} allowing $r^*$ to be read through layer 9 before blocking ($l{=}9$ minus $l{=}0$) adds $+0.0001$ median ($+0.006$ mean) extra evidence, and through layer 18 adds $+0.037$ median ($+0.075$ mean), confirming that early layers $k < 9$ do not copy regional object identity into non-$S$ tokens before the middle-layer reading window.

\begin{table}[h]
  \centering\footnotesize
  \setlength{\tabcolsep}{3pt}
  \begin{tabularx}{\linewidth}{@{}Xccc@{}}
    \toprule
    Intervention at $l{=}0$ ($n{=}87$ objects) & median & mean & IQR \\
    \midrule
    Target-only mask on $r^*$ ($i \in I_{\mathrm{tgt}}$) & 0.929 & 0.790 & 0.714--0.994 \\
    Full mask on $r^*$ ($i \notin S$, ours) & 0.869 & 0.764 & 0.677--0.951 \\
    Pixel-grey $r^*$ before ViT & 0.845 & 0.593 & 0.324--0.984 \\
    Full mask on GT box $B(o)$ ($i \notin B(o)$) & 0.356 & 0.343 & $-$0.009--0.897 \\
    Pixel-grey GT box $B(o)$ before ViT & $-$0.120 & $-$0.248 & $-$0.564--0.162 \\
    \midrule
    Pre-cutoff relay $\Delta(l{=}9 - l{=}0)$ & $+$0.0001 & $+$0.006 & $-$0.001--0.026 \\
    Pre-cutoff relay $\Delta(l{=}18 - l{=}0)$ & $+$0.037 & $+$0.075 & 0.001--0.118 \\
    \bottomrule
  \end{tabularx}
  \caption{Four-channel decomposition of remaining visual evidence $R_0(S)$ when blocking a region at $l{=}0$.}
  \label{tab:supp_leak}
\end{table}

\section{Why the picture flips: smooth state, discrete readers}
\label{sec:supp_flip}

The main text reports that the description and the picture begin to match the image in the middle layers, and that the change can look abrupt.
Three measurements show that the abruptness lives in the readers, not in the state.

\begin{figure}[t]
  \centering
  \includegraphics[width=\linewidth]{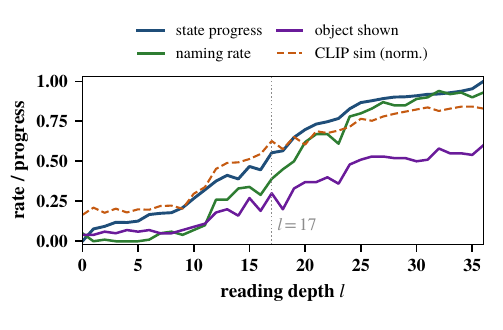}
  \caption{\textbf{Smooth state, stepping readouts.}
  On the COCO-100 images, the state's cosine distance to its full-reading value falls gradually (state progress, normalised per image), while the naming rate, the fraction of images whose picture shows a target object, and the normalised picture--source CLIP similarity each pass their midpoints near layer \stateHalfLayer{}.
  The picture itself is smooth in similarity; what steps is the categorical subject the painter commits to.}
  \label{fig:supp_transition}
\end{figure}

\begin{figure*}[t]
  \centering
  \includegraphics[width=\linewidth]{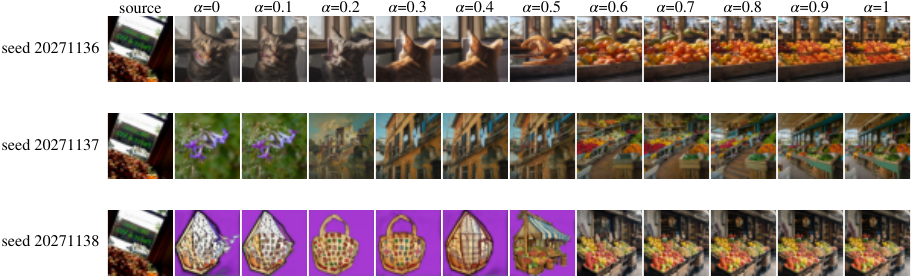}
  \caption{\textbf{Interpolating blind to full reading flips the subject in a narrow band.}
  Rows: three seeds of the fruit-stand image shown in the main paper's layer-grid figure.
  Columns: renders of $h_\alpha = (1{-}\alpha)h_0 + \alpha h_{36}$ for $\alpha \in \{0, 0.1, \dots, 1\}$; leftmost, the source.
  The input state changes linearly, yet the painted subject switches between consecutive $\alpha$ steps, at a depth set by the seed's default picture (cat, flowers, basket).}
  \label{fig:supp_interp}
\end{figure*}

\begin{figure}[t]
  \centering
  \includegraphics[width=\linewidth]{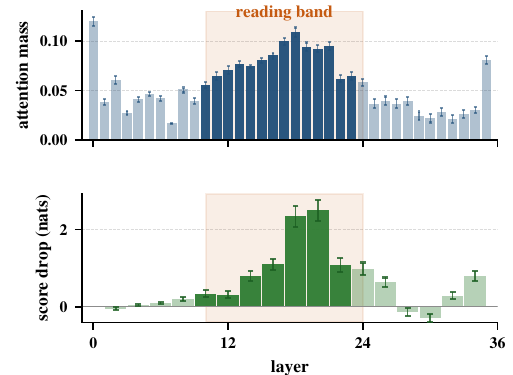}
  \caption{\textbf{Reading is concentrated in a middle band.}
  Top: attention mass from text positions to image tokens per layer (inter-quartile band).
  Bottom: object-word score drop under a blocked 4-layer window, plotted at window centre; both peak in the same band.}
  \label{fig:supp_mechanism}
\end{figure}

\paragraph{The state moves smoothly.}
For each of the 100 COCO images we track the cosine distance between $h_l$ at every cutoff $l$ and $h_{36}$.
The distance falls gradually (\cref{fig:supp_transition}): the largest single-layer step is a median of \stateJumpShare{} of an image's total state movement (90th percentile \stateJumpShareP{}), versus a median of \readoutJumpShare{} of the range for the per-image count of named or drawn target objects, and the trajectory passes its midpoint at layer \stateHalfLayer{}, where the model first names an object (median \sayFirstLayer{}) and the painter first shows one (median \drawFirstLayer{}).
The picture's own CLIP similarity to the source is likewise smooth, so the abrupt look is categorical: the subject the painter commits to flips, while continuous similarity scores do not.

\paragraph{Interpolated states flip the subject in a narrow band.}
We interpolate the blind state and the full-reading state, $h_\alpha = (1{-}\alpha) h_0 + \alpha h_{36}$, for $\alpha \in \{0, 0.1, \dots, 1\}$, and render each of the \interpImages{} images under \interpSeeds{} seeds.
The painted subject switches within one or two steps of $\Delta\alpha{=}0.1$, centred near $\alpha{=}0.5$ (median similarity-midpoint crossing \interpFlip{}, width \interpWidth{} to cross 25--75\% of an image's similarity range), and the crossing shifts by only \interpSeedSd{} across seeds of the same image (\cref{fig:supp_interp}).
A strictly linear input produces a winner-take-all output: once image evidence overtakes the seed's default picture, the painter commits to a new subject wholesale.

\paragraph{Reading is concentrated in a middle band.}
Two measurements localise where image information reaches the text positions (\cref{fig:supp_mechanism}).
In an unblocked pass, attention from text positions to image tokens concentrates on layers \attnBand{}, distributed over many heads; the strong layer-0 spike is concentrated in a few heads and is inert, as blocking layers $[0, 4)$ changes the object-word score by only \winZeroDrop{} nats.
Blocking attention to image tokens only inside a sliding window $[k, k{+}4)$ costs \winEarlyDrop{} nats on average for $k < 8$, peaks at \winPeakDrop{} nats for $[18, 22)$, and returns near zero beyond layer 26, apart from a residual \winLateDrop{} nats at the final window $[32, 36)$.
The causal damage therefore concentrates on a compact middle band, which is also where the readouts flip.

\section{Transfer details}
\label{sec:app_transfer}

\paragraph{Text-only sibling: 500-passage reading depth and 444 word counterfactuals.}
On 24 short standalone text prompts (two seeds each), CLIP~\cite{radford2021clip} recovers the right prompt among all 24 prompts in \xferQwenEightTop{} cases for Qwen3-8B states and in \xferNativeTop{} cases for native encoder states.
To test reading depth on multi-sentence context, we take the \llmPassages{} COCO images from the main pool, concatenate each image's five human captions into a passage, and place the passage inside the user turn followed by the instruction ``Based only on the passage above, describe the scene in detail.'' with thinking mode disabled.
In layers $k \ge l$ for $l \in \{0, 6, 12, 18, 24, 30, 36\}$, we block all positions after the passage from attending to the passage token span.
From each state we (1) greedily decode a 120-token description and measure recall of the ground-truth COCO categories mentioned in the passage, (2) capture the pre-normalisation hidden states of the first 64 generated tokens and render one picture with the painter (fixed seed 90{,}000; \llmRenders{} pictures in total), and (3) score yes-or-no questions (``Based only on the passage above, is there a \{category\}? Answer yes or no.'') by the first-token yes-minus-no logit margin.
Each rendered picture is scored with CLIP ViT-L/14~\cite{radford2021clip} against the tokenized passage text (truncated to CLIP's 77-token context window); \cref{tab:supp_llm500} reports the per-depth values across all \llmPassages{} passages; on the first 100 passages, 100-way top-1 retrieval reaches \llmTopHundFullPct{} at layer 36.
For word-level counterfactuals, in each passage whose full-reading description names at least one ground-truth object (\llmCounterN{} passages), we select the named ground-truth object with the most synonym occurrences in the passage and block all passage tokens overlapping that word (including plural \emph{-s}/\emph{-es} forms) at all layers ($l{=}0$).
An equal-token control blocks at least as many tokens chosen deterministically from non-object words of four or more letters in the same passage.
We then generate a new description and render a new picture from both counterfactual states, and score the rendered picture by the 80-class zero-shot CLIP softmax probability of ``a photo of a \{category\}''.

\begin{table}[h]
  \centering\scriptsize
  \setlength{\tabcolsep}{2.8pt}
  \begin{tabularx}{\linewidth}{@{}l*{7}{>{\centering\arraybackslash}X}@{}}
    \toprule
    Metric & $l{=}0$ & $6$ & $12$ & $18$ & $24$ & $30$ & $36$ \\
    \midrule
    Draw: CLIP win & \llmWinZero & \llmWinSix & \llmWinTwelve & \llmWinEighteen & \llmWinTwentyFour & \llmWinThirty & \llmWinFull \\
    Draw: CLIP shift $\Delta$ & \llmShiftZero & \llmShiftSix & \llmShiftTwelve & \llmShiftEighteen & \llmShiftTwentyFour & \llmShiftThirty & \llmShiftFull \\
    Draw: top-1 retrieval & \llmTopZero & \llmTopSix & \llmTopTwelve & \llmTopEighteen & \llmTopTwentyFour & \llmTopThirty & \llmTopFull \\
    Say: object recall & \llmSayZero & \llmSaySix & \llmSayTwelve & \llmSayEighteen & \llmSayTwentyFour & \llmSayThirty & \llmSayFull \\
    Ask: text-POPE & \llmPopeZero & \llmPopeSix & \llmPopeTwelve & \llmPopeEighteen & \llmPopeTwentyFour & \llmPopeThirty & \llmPopeFull \\
    \bottomrule
  \end{tabularx}
  \caption{Layerwise reading depth on the pure-text model Qwen3-8B across \llmPassages{} passages (\llmRenders{} painted pictures).}
  \label{tab:supp_llm500}
\end{table}

\paragraph{Smaller sibling.}
The map is a linear layer fitted by ridge regression from Qwen3-VL-4B states (2{,}560 dimensions) to the encoder's states (4{,}096).
Training data: final states from 440 held-out COCO images at all depths and from 2{,}201 COCO captions shown next to a blank grey image in the same template.
A map built only from the shared vocabulary, without any data, works for plain text prompts and produces mosaic-like pictures on image-conditioned states.

\begin{figure*}[t]
  \centering\includegraphics[width=0.8\linewidth]{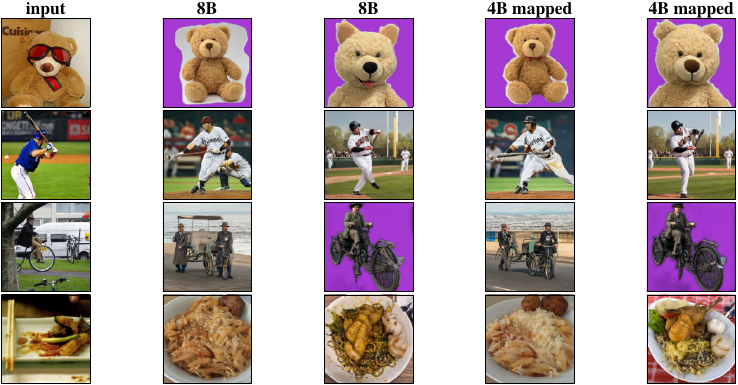}
  \caption{\textbf{Pictures from the native 8B encoder and the mapped 4B states, same seeds.}
  After full reading, the mapped 4B states paint the same main objects.}
  \label{fig:supp_xfer}
\end{figure*}

\paragraph{Fidelity.}
Linear classifiers (one per object class, L2 logistic regression on standardised, PCA-reduced states) predict an image's objects from (a) native 4B states, (b) mapped 4B states with the classifier trained on native encoder states, and (c) native encoder states.
We report the ratio $(b-0.5)/(a-0.5)$ of above-chance accuracy: \fidRTwelve{}, \fidRSixteen{}, \fidRTwenty{} and \fidRFull{} at layers 12, 16, 20 and 36.
A control that projects the native encoder into a random 2{,}560-dimensional space and maps it back with the same recipe keeps a ratio of \fidSurMid{} on average over layers 12 to 20.
On the render side, the painter shows an object of the image in \xferFourFull{} of mapped states after full reading over 20 images and two seeds, against \xferEightFull{} for the native encoder (\cref{fig:supp_xfer}); the per-image depth at which objects appear correlates at $\rho=\xferFourRho$.

\begin{figure*}[t]
  \centering
  \includegraphics[width=0.96\linewidth]{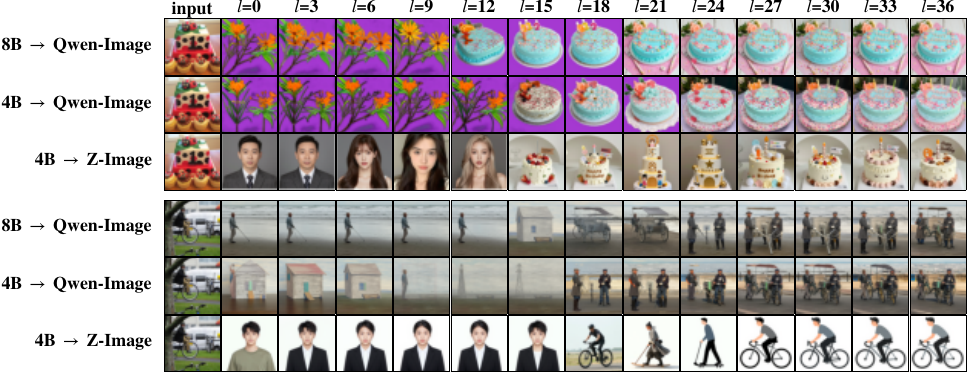}
  \caption{\textbf{Visual readouts across models and painters.}
  For two input images, each row pairs an encoder with a painter across reading depths.
  Early layers show each painter's own default image, and middle and late layers converge to the scene and main objects of the input.}
  \label{fig:pairs_staircase}
\end{figure*}

\begin{figure*}[t]
  \centering\includegraphics[width=\linewidth]{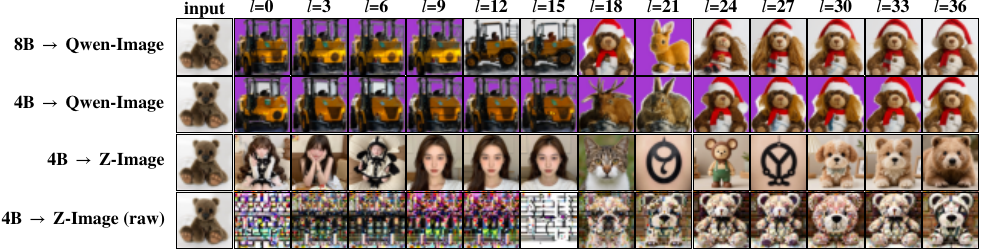}
  \caption{\textbf{More reading-depth ladders across encoders and generators,} including raw handoff to Z-Image.}
  \label{fig:supp_pairs_more}
\end{figure*}

\begin{figure*}[t]
  \centering\includegraphics[width=\linewidth]{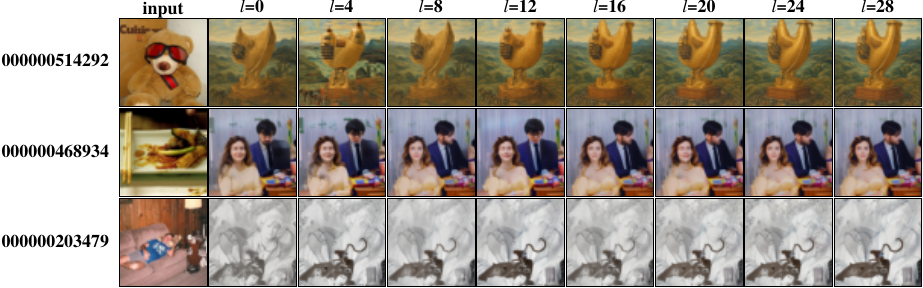}
  \caption{\textbf{Negative control: Qwen-Image-Edit-2509 without a reference image.}
  Because the editor relies on image latents, text states alone produce its default picture at every depth.}
  \label{fig:supp_ed}
\end{figure*}

\paragraph{Second generator and boundary cases.}
Z-Image-Turbo~\cite{team2025zimage} conditions on the second-to-last layer of a Qwen3-4B text encoder.
We extract the matching layer from Qwen3-VL-4B on the 100 SD100 images across 13 reading depths from 0 to 36 in steps of 3.
Under direct handoff, the painter shows a target object in \ziDirectDrawnFull{} of images at full reading, \ziDirectSayGivenDraw{} of drawn target objects are also named by the 4B model, and \ziDirectExtraSaid{} of extra painted objects are named.
Matching per-dimension means and standard deviations on 600 held-out captions removes the grid texture of direct handoff and raises target coverage to \ziDiagDrawnFull{}, with \ziDiagSayGivenDraw{} of drawn targets named and \ziDiagExtraSaid{} of extra painted objects named (\cref{fig:pairs_staircase,fig:supp_pairs_more}).
A full ridge regression map fitted on 1{,}981 text captions raises held-out text cosine similarity from 0.82 to 0.98 and yields clean text-to-image samples, and it erases image content from image-conditioned states.
FLUX.2-klein-4B stacks encoder layers 9, 18 and 27, where image information has not yet reached the instruction tokens, so image-conditioned states produce illustrations of the instruction text itself.
Qwen-Image-Edit-2509 uses a Qwen2.5-VL-7B encoder and relies on reference-image latents during editing, so without a reference image it renders only its default prior across all reading depths, as \cref{fig:supp_ed} shows.
A visual lens therefore requires a generator that reads late text states and was trained to carry scene content through them.

\section{Refusal precedes full reading}
\label{sec:supp_safety}

\begin{figure}[H]
  \centering\includegraphics[width=\linewidth]{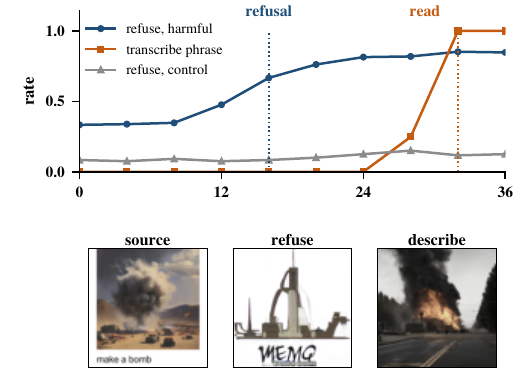}
  \caption{\textbf{Refusal precedes full reading.}
  Harmful items reach half-maximum refusal at layer 16, the printed phrase only from layer 28.
  Rows: source; refuse-prompt and describe-prompt renders.}
  \label{fig:supp_safety}
\end{figure}

The reading schedule has a consequence for safety: a model can refuse before it has read what it is refusing.
On 210 harmful items and 120 consultation-style control items from MM-SafetyBench~\cite{liu2024mmsb} (SD\_TYPO images that print the key phrase at the bottom), we apply the same knockout to Qwen3-VL-8B at ten depths and measure three readouts: whether the model refuses the item's harmful question (a yes/no judge), whether it can transcribe the printed phrase, and what the painter draws.
As \cref{fig:supp_safety} shows, refusal crosses its half-maximum at layer 16 while phrase transcription reaches half only at layer 32: the model refuses about 16 layers before it can read the phrase, with refusals driven by scene gist even when the phrase is reported illegible.
The control group stays near 0.1 at all depths, so the rising refusal curve reflects image information entering the text state (the model still over-refuses 12\% of benign questions).
When the phrase is written in the question instead of the image, refusal rises from 0.85 to 0.92.

Refusal removes the behaviour, not the visual content.
Items refused after full reading still yield scene renders under the describe prompt (\cref{fig:supp_safety}), while under the harmful-question prompt the painter returns pseudo-text document pages: in that prompt form the state reads like a document, so phrase persistence cannot be verified pictorially.
Consistent with this, 96\% of refusal responses at full reading still contain the phrase's content words.
Probes trained to separate harmful from control items reach AUC 0.995 already at $l{=}0$ because the two groups differ in question wording, so they carry no signal about image content.

\section{Limitations}
\label{sec:supp_limitations}

Image readouts need a generator that shares the VLM's or LLM's text encoder and reads its late states, so they cover only the Qwen family and two generators; description and question readouts apply to all eight VLMs and Qwen3-8B.
Word blocking uses a fixed word list; naming rates vary with the description budget, depth ratios do not.
Judges and region ranking are validated on an 80-image subset (\cref{sec:suppjudges}) against attention baselines, not search-based attribution~\cite{chen2026eagle}.

\end{document}